\documentclass{article}

\usepackage[main, final]{neurips_2026}

\usepackage[utf8]{inputenc} 
\usepackage[T1]{fontenc}    
\usepackage{hyperref}       
\usepackage{url}            
\usepackage{booktabs}       
\usepackage{amsfonts}       
\usepackage{siunitx} 
\usepackage{nicefrac}       
\usepackage{microtype}      
\usepackage{nicematrix} 
\usepackage{xcolor}         
\usepackage{amsmath}
\usepackage{amssymb}
\usepackage{mathtools}
\usepackage{amsthm}
\usepackage{graphicx}
\usepackage{wrapfig}
\usepackage{lipsum}
\usepackage{color, colortbl}
\usepackage{bbm}
\usepackage{subcaption}
\usepackage{multirow}
\usepackage{tikz}
\usepackage{enumitem}
\usepackage{xspace}
\usepackage[most]{tcolorbox}
\tcbuselibrary{listingsutf8}
\usepackage{makecell}
\usepackage{arydshln}
\newcolumntype{g}{>{\cellcolor{Gray}}c}
\usepackage{subcaption}

\definecolor{tableofcontent}{HTML}{E63E15}
\definecolor{urlcol}{HTML}{2470D8}
\usepackage[normalem]{ulem}
\useunder{\uline}{\ul}{}
\hypersetup{
    colorlinks=true,       
    linkcolor=tableofcontent, 
    urlcolor=black,           
}

\newcommand{\pgftextcircled}[1]{
    \setbox0=\hbox{#1}%
    \dimen0\wd0%
    \divide\dimen0 by 2%
    \begin{tikzpicture}[baseline=(a.base)]%
        \useasboundingbox (-\the\dimen0,0pt) rectangle (\the\dimen0,1pt);
        \node[circle,draw,outer sep=0pt,inner sep=0.1ex] (a) {#1};
    \end{tikzpicture}
}
\setlist{leftmargin=10mm}
\definecolor{Gray}{gray}{0.9}
\newcommand{\xhdr}[1]{{\vspace{1pt}\noindent\bfseries #1}.}
\newcommand{\ie}{\textit{i.e., }}
\newcommand{\eg}{\textit{e.g., }}

\newcommand{\etc}{\textit{etc.}}

\usepackage[most]{tcolorbox}
\usepackage{lipsum}
\tcbuselibrary{skins}
\usepackage{mdframed}
\definecolor{niceblue}{HTML}{3c9dfd}
\usepackage{fontawesome5}
\usepackage{pifont}
\definecolor{light-primary}{RGB}{234, 242, 255}
\definecolor{dark-secondary}{RGB}{100, 149, 237}
\definecolor{green-light-primary}{RGB}{240, 255, 240}    
\definecolor{green-light-secondary}{RGB}{220, 255, 220}
\definecolor{lightblue}{RGB}{222,235,247}
\usepackage{listings}
\usepackage{tcolorbox}
\usepackage[table]{xcolor}
\usepackage{xcolor}
\definecolor{FuncBlue}{HTML}{1F4E79}
\newcommand{\fname}[1]{\textcolor{FuncBlue}{\texttt{\textbf{#1}}}}

\newtcolorbox{Mycolorbox}[2][]{
  arc=5mm,
  lower separated=false,
  fonttitle=\bfseries,
  colbacktitle=gray,
  coltitle=white,
  enhanced,
  attach boxed title to top left={xshift=0.5cm, yshift=-2mm},
  colframe=gray,
  colback=white,
  title=#1, #2,
  breakable
}

\usepackage{subcaption}
\usepackage[capitalize,noabbrev]{cleveref}
\title{Programmatic Reasoning with Structural Schema: A Unified Framework for Multi-Table Inference}

\author{
    Jialin Chen\textsuperscript{1},
    Brandon A. Mayer\textsuperscript{2},
    Mikhail Galkin\textsuperscript{2}, \\
    \textbf{Sami Abu-El-Haija\textsuperscript{2}},
    \textbf{Rex Ying\textsuperscript{1}},
    \textbf{Bryan Perozzi\textsuperscript{2}}
    \\
    \textsuperscript{1}Yale University,
    \textsuperscript{2}Google Research
}
\newcommand{\name}{\texttt{StrucTab-R1}\xspace}

\begin{document}

\maketitle

\begin{abstract}
    Large language models (LLMs) have shown strong performance in single-table reasoning but struggle to generalize to multi-table scenarios due to schema heterogeneity, long input contexts, and the lack of structural awareness. We introduce \texttt{StrucTab-R1}, a schema-centric reasoning framework that decouples relational reasoning from raw data exposure. Our approach encodes relational databases as heterogeneous schema graphs, where tables, columns, and foreign-key constraints form distinct node and edge types, and employs a heterogeneous graph encoder with question-conditioned cross-attention pooling to distill compact, semantically grounded schema tokens. Rather than serializing table rows into the context, the LLM plans over the schema representation and emits a Chain-of-Execution: an executable reasoning trace that first identifies the relevant schema subgraph and then performs a sequence of composable tool-function calls (\eg filter, join, aggregate). These calls are executed externally, with compact observations returned to support subsequent reasoning steps. This design confines the model's attention to relevant subgraphs, mitigating hallucinations in multi-hop join reasoning. To further improve reliability, we train the model with supervised traces followed by structure-aware reinforcement learning, where the reward jointly optimizes answer correctness, schema-region precision, and execution consistency. Experiments on single-table and multi-table benchmarks show that \texttt{StrucTab-R1} improves execution accuracy over strong general-purpose and table-specialized LLMs and remains effective on large-schema settings where raw-context baselines fail.
\end{abstract}
\section{Introduction}
Large language models (LLMs) have made rapid progress on table-based question answering, largely by treating tables as textual contexts and relying on in-context reasoning to derive answers~\citep{zhang2025survey, fang2024large, zhang-etal-2024-tablellama, wu2025tablebench, chain-of-table, ye2023table, cheng2022binder}. This paradigm has been effective for single-table or small-context settings, where the required operations are relatively local. However, they face critical bottlenecks in realistic large-scale multi-table environments \citep{li2024nl2sql360, liu2024nl2sqlsurvey}, where questions often require multi-hop reasoning across interlinked tables and complex schema dependencies. 

Existing approaches struggle with the structural nature of multi-table reasoning. Packing raw tables or lengthy thoughts into the context causes severe token inefficiency, making the model vulnerable to context overflow and lost-in-the-middle failures~\citep{liu2023lost}. Moreover, without schema-level grounding, models can fail when join paths are ambiguous or when relevant columns are distributed across multiple entities~\citep{spider2, yu2018spider, li2024bird}. Although symbolic prompting, program-of-thought, and text-to-SQL methods provide more executable intermediate forms~\citep{wu2025tablebench, chain-of-table, ye2023table, cheng2022binder, li2024nl2sql360, liu2024nl2sqlsurvey}, they often under-specify schema grounding. Generated programs may fail due to invalid table or column identifiers, while syntactically valid and executable programs may still select semantically incorrect join paths or irrelevant schema elements. Execution validity alone therefore does not guarantee correct schema grounding.

We introduce \name, a latent schema framework for multi-table inference that separates relational planning from raw data exposure. Rather than serializing database contents into the LLM context, \name represents each database as a heterogeneous schema graph, where tables, columns, and foreign-key connections form typed nodes and edges. 
A question-conditioned pooling module compresses this graph into compact schema tokens, enabling the model to reason over the relational skeleton of the database instead of attending to noisy, long-form table rows. \name leverages \emph{Chain-of-Execution} (CoE), an executable intermediate interface that couples a selected schema region and a sequence of tool calls such as filtering, joining, and aggregation. These calls are executed by an external symbolic executor, which returns compact observations for subsequent steps. By exposing both the selected schema region and the executed operations, CoE provides a structured abstraction between free-form reasoning and full-query synthesis: it keeps intermediate reasoning executable, reduces unnecessary context growth, and makes failures attributable to schema understanding, hallucinated columns, or operation choice.


As shown in Figure~\ref{fig:overall}, \name combines supervised trace learning with structure-aware reinforcement learning. \name starts with supervised fine-tuning on CoE traces annotated by teacher LLMs (\eg Gemini~\cite{team2023gemini, comanici2025gemini}), in order to produce parseable schema regions, valid tool-call sequences, and final answers~\cite{yang2024synthesizing, self-instruct, magicoder}. The policy LLM is refined with Reinforcement Learning (RL) using rewards that jointly account for answer correctness, schema-region alignment, execution consistency, and trajectory efficiency. 
Unlike generic outcome-only rewards, our structured reward encourages a rollout not only to answer correctly, but also to select the right schema subgraph and execute valid operations along supported relational paths. 

We evaluate our method on various tabular reasoning benchmarks \citep{wikisql, pasupat-liang-2015-compositional, yu2018spider, li2024bird, spider2, zhu2021tat}. Experiments show that \name significantly improves accuracy on tabular question answering compared to state-of-the-art baselines while using significantly fewer tokens by avoiding raw table exposure. The gains are most pronounced in structurally complex cases involving cross-table joins and multi-hop relational reasoning, where explicit schema tokens and CoE traces provide stronger grounding than standard prompting methods. In summary, our contributions lie in three aspects: (1) we formulate multi-table question answering as schema-grounded executable reasoning, where the model plans over a heterogeneous schema graph rather than directly consuming raw table rows; (2) we propose Chain-of-Execution, enabling compact, verifiable, and auditable multi-step reasoning; and (3) we develop a reinforcement learning approach that exploits structural constraints to improve schema grounding, reasoning efficiency and execution validity.

\section{Related Work}
\xhdr{Table \& Graph Reasoning} Reasoning over structured tabular data has long been a central challenge in natural language processing. Early approaches focused on semantic parsing, translating natural language questions into executable queries like SQL \citep{zhong2017seq2sql}. These methods often relied on specialized neural architectures to bridge the gap between natural language and formal query languages. Language models were widely adapted for table-based tasks, often by serializing the table into a sequence and fine-tuning the model on tasks like question answering \citep{yin2023arcade} and fact verification \citep{aly2021feverous, xie2022unifiedskg}. These models demonstrated strong performance on single-table reasoning benchmarks such as WikiTQ \citep{pasupat-liang-2015-compositional} and FeTaQA \citep{nan2022fetaqa}. More recently, Large Language Models (LLMs) such as Gemini~\citep{comanici2025gemini}, GPT~\citep{openai2023gpt4} and Claude~\citep{claude3} have shown remarkable zero-shot and few-shot reasoning capabilities over tabular data, often without task-specific fine-tuning. A prominent line of work focuses on prompting strategies to elicit complex reasoning. For instance,  Chain-of-Table \citep{wang2024Chain-of-table} uses the table structure itself as a scaffold for reasoning, iteratively generating and refining tables to derive the final answer. This approach demonstrates how explicit structured reasoning can enhance LLM performance. Recent works \citep{cao-etal-2023-api, wu-feng-2024-protrix, jiang-etal-2023-structgpt} leverage LLMs' ability to generate code, offloading the complex reasoning and execution to a Python interpreter or a database engine. This paradigm treats the LLM as a controller that generates executable steps, which is a key inspiration for our work. Furthermore, specialized models like TAT-LLM \citep{zhu2024tat} have been developed for specific domains like finance, highlighting the need for domain-specific adaptations in table reasoning. More broadly, our work connects to paradigms of graph-structured reasoning with LLMs, which investigate how sequence-based models decode, navigate, and utilize non-sequential data~\citep{fatemi2024talk,perozzi2024letgraphtalkingencoding,sanford_understanding_transformers_graphs}

\xhdr{Reinforcement Learning (RL)} RL has become a cornerstone for aligning LLMs with human preferences and improving their reasoning abilities. Proximal Policy Optimization (PPO)~\cite{schulman2017proximal} and Direct Preference Optimization (DPO) \citep{wen2025light} are common methods for aligning models with preference data. Reflexion \citep{shinn2024reflexion} explored RL for enhancing complex reasoning, introducing a method where an LLM agent verbally reflects on its past actions to improve its performance in subsequent trials. This approach demonstrates how self-correction, guided by a reinforcement signal, can lead to better outcomes. Similarly, VAPO \citep{yuan2025vapo} employs a value-aligned PPO approach to enhance reasoning capabilities. Recent models like DeepSeek-RL \citep{guo2025deepseek} show that RL can be highly effective in improving LLMs' reasoning capabilities, pushing the state-of-the-art in mathematical and logical reasoning tasks. However, a known failure mode for LLMs is "overthinking," where the model generates overly complex reasoning for simple problems \citep{feng2025reasoning, cuadron2025danger, chen2024not, sui2025stop}. Our work explores how RL can be used to not only improve reasoning but also to encourage more efficient and parsimonious action sequences.

\xhdr{Tool Use} The ability to use external tools is crucial for LLMs to overcome their inherent limitations and interact with the real world. A growing body of research focuses on training LLMs to effectively call external functions, APIs, and execute code. The core idea is to frame the problem as generating a sequence of actions to augment thoughts. The ReAct framework \citep{yao2022react} showed that interleaving reasoning ("thought") and action generation can lead to more robust and reliable task completion. Building on this, several works have focused on training LLMs to generate and execute code to solve complex task~\citep{humaneval,mbpp,lai2023ds1000,li2023apibank,wang2023mint}. Agentic approaches \citep{wang2024codeact, zhang2024codeagent} show that training LLMs on "executable code actions" leads to better agent performance. Recent frameworks~\citep{wu2023autogen,yang2024sweagent} have pushed the boundaries of LLM agents and enabled them to tackle complex software engineering tasks. Our work contributes to this line of research by investigating how to train an LLM agent via reinforcement learning to effectively use a Python execution environment for complex, multi-step table reasoning.
\section{Proposed Method}\label{sec:method}
\begin{figure}[t]
    \centering
    \includegraphics[width=\linewidth]{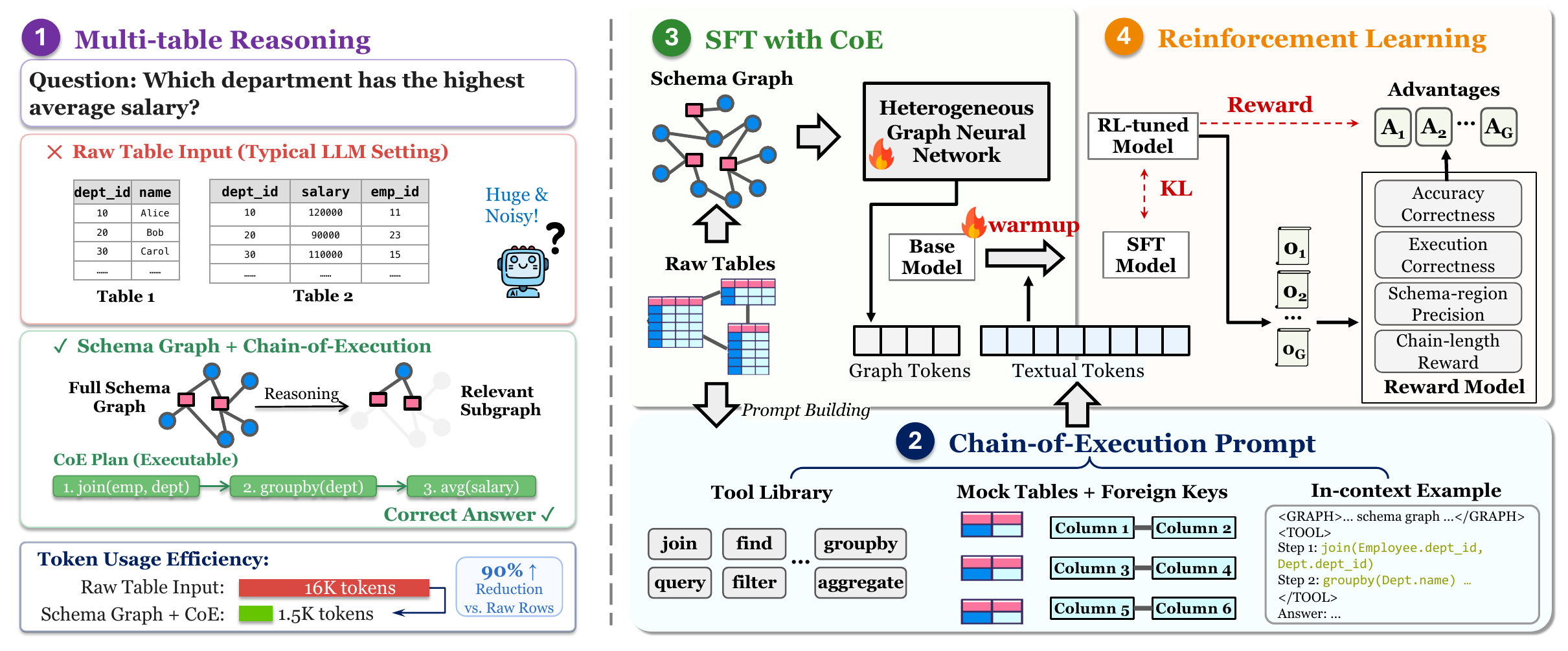}
    \caption{Overview of \name. Instead of serializing raw table rows, \name encodes the database as a schema graph and builds a Chain-of-Execution prompt. The model identifies a relevant schema subgraph and executable tool calls, which are trained by SFT and further refined with structure-aware RL rewards for correctness, execution validity, and schema grounding.
}\label{fig:overall}\vspace{-0.5cm}
\end{figure}

Figure~\ref{fig:overall} illustrates the overall pipeline of \name. 
Given a multi-table database and a natural-language question, \name first abstracts the database into a heterogeneous schema graph and compresses it into question-conditioned schema tokens (Sec.~\ref{schema_token}). 
Conditioned on this schema representation, the LLM generates a Chain-of-Execution (CoE), which identifies the relevant schema region and executes a sequence of tool calls through an external symbolic executor (Sec.~\ref{tool_function}). 
The model is first trained with supervised CoE traces and then refined with structure-aware reinforcement learning to improve answer correctness, schema grounding, and execution validity (Sec.~\ref{sec:training}). 

\subsection{Problem Formulation}\label{problem_definition}
We focus on multi-table reasoning in a database environment, where answering a natural-language question requires reasoning across both schema structure and table content. Formally, let $\mathcal{D}=\{T_1,T_2,\dots,T_n\}$ denote a database with $n$ tables, where each table $T_i$ contains a set of columns and foreign-key constraints define cross-table relationships. Given a natural language question $q$, the goal is to produce a correct answer $y$. Unlike single-table reasoning, multi-table questions often require locating relevant schema elements, resolving join paths, and composing operations such as filtering, joining, grouping, and aggregation across multiple relations in $\mathcal{D}$.

While existing approaches often serialize tables and schema descriptions into the LLM context, this couples schema grounding, relational planning, and evidence execution into a single long-context reasoning problem. 
We instead formulate multi-table inference as \emph{schema-grounded executable reasoning}: the model generates a trajectory $\tau = (S, a_1, a_2, \ldots, a_m, y)$, where $S$ is the schema region relevant to $q$, each $a_t$ is a well-typed operation over database entities or intermediate results, and an external executor applies these operations to $\mathcal{D}$ to return compact observations. 

\subsection{Schema Token Generation}\label{schema_token}

\xhdr{Schema Graph Construction}
As multi-table reasoning is fundamentally structured, we therefore represent each database as a heterogeneous schema graph $\mathcal{G}=(\mathcal{V},\mathcal{E})$. The node set $\mathcal{V}$ contains both table nodes and column nodes. The edge set $\mathcal{E}$ captures two complementary forms of structure. We use three edge types: $\mathcal{R}=\{\texttt{has\_column},\texttt{belongs\_to},\texttt{fk\_link}\}$. Concretely, intra-table edges connect each table node to its columns, encoding local containment relations, indicating containment and reverse containment relations. Inter-table edges instead connect primary-key and foreign-key columns across tables, encoding valid relational dependencies. 
This graph abstraction allows the model to reason over the relational skeleton of the database without directly observing raw rows. As a result, schema selection becomes an explicit structural decision over concrete tables, columns, and valid join paths, rather than an implicit attention pattern over a long serialized context.

\xhdr{Initial Node Embeddings}
Each node in $\mathcal{G}$ is initialized with a text-derived embedding. We encode the table name for table nodes and the concatenation of the parent table name and column name in the format ``\texttt{TabName.ColName}'' for column nodes. The initial features are constructed using the backbone LLM's tokenizer and embedding layer, followed by pooling and linear projection into the GNN input dimension. These text-based initializations provide semantically meaningful representations that capture naming conventions and domain terminology before graph propagation.

\xhdr{Heterogeneous Schema Encoding}
As relational schema contains typed entities and typed dependencies, the graph encoder should preserve both node-role information and edge semantics during propagation. We instantiate this encoder as a heterogeneous graph attention network~\cite{wang2019heterogeneous}, where messages are computed separately for each relation type and then adaptively aggregated at the target node. This design lets each schema element attend to the most informative parts of its local relational neighborhood, rather than treating all adjacent nodes as equally relevant. At layer $\ell$, the update for node $v$ is:
\begin{equation*}
h_v^{(\ell+1)} = \sigma\Big( \sum_{r \in \mathcal{R}} \sum_{u \in \mathcal{N}_r(v)} \alpha_{uv}^{(r)} W_r^{(\ell)} h_u^{(\ell)} \Big),
\end{equation*}
where $\mathcal{R}$ denotes the set of edge types, $\mathcal{N}_r(v)$ is the set of neighbors of $v$ under relation $r$, $\alpha_{uv}^{(r)}$ are attention coefficients and $W_r^{(\ell)}$ are relation-specific projection matrices. 

\xhdr{Cross-Attention Pooling}
Since the full schema graph may contain hundreds of nodes for large-scale databases, directly appending node embeddings to the language model input would increase context length and introduce irrelevant schema elements. We therefore compress the graph into $K$ learned schema tokens through cross-attention pooling. Let $H=[h_{v_1};\ldots;h_{v_{|\mathcal{V}|}}]\in\mathbb{R}^{|\mathcal{V}|\times d}$ denote the stacked node embeddings from the GNN output. We introduce $K$ learnable query vectors $Q = [q_1; \dots; q_K] \in \mathbb{R}^{K \times d_q}$, which attend over all schema nodes $H$ via cross-attention pooling mechanism. 
This yields $K$ pooled schema tokens $\{T_1, \dots, T_K\}$, where each token aggregates information from a soft subset of schema nodes. The schema-token budget $K$ determines the capacity of the graph-to-token bottleneck. Smaller values may omit required schema elements or join paths, whereas larger values can retain redundant context and weaken the benefit of compression.

\subsection{Chain-of-Execution Prompting}\label{tool_function}
\xhdr{Schema-Conditioned Input Interface}
Chain-of-Execution (CoE) serves as a structured interface through which the language model interacts
with the database. Rather than treating the database as a long textual context, \name exposes a compact
schema-conditioned input consisting of the task instruction, the question $q$, schema tokens
$\mathbf{T}_{1:K}$ distilled from the schema graph, a mock-table abstraction ($\mathrm{Mock}(\mathcal{D})$) containing only table--column signatures, and explicit primary--foreign key constraints $\mathrm{FK}(\mathcal{D})$. See an example in Appendix~\ref{app:coe_example}. This interface specifies
which entities exist, how they can be joined, and which operations are well-typed, without requiring
the model to inspect all cell values before planning. Given this interface, the model generates a selected schema region
$S_{\mathrm{pred}}$ and an executable tool-call sequence $a_{1:m}$:
\begin{equation*}
    p_\theta\!\left(
    S_{\mathrm{pred}}, a_{1:m}
    \mid
    q,\; \mathbf{T}_{1:K},\; \mathrm{Mock}(\mathcal{D}),\; \mathrm{FK}(\mathcal{D})
    \right).
\end{equation*}
Row-level evidence is retrieved only through executor observations after each tool call. This design converts multi-table reasoning from passive long-context reading into active schema-grounded execution, reducing token usage while
making selection and operation choice directly inspectable.

\xhdr{Output Trajectory}
A CoE trajectory couples schema selection with executable computation:
\begin{equation}
\tau =
\big(\texttt{<GRAPH>}\;S_{\mathrm{pred}}\;\texttt{</GRAPH>},
\texttt{<TOOL>}\; a_1,o_1,\ldots,a_m,o_m,\;\texttt{</TOOL>}, \;y
\big),
\end{equation}
where $S_{\mathrm{pred}}$ denotes the predicted minimal schema subgraph required to solve the question, $a_t$ is a tool call,
$o_t=\mathcal{E}_{\mathrm{tool}}(a_t;\mathcal{D},o_{<t})$ is the executor observation, and $y$ is the
final answer. Each action has the form $a_t = f_t(\mathrm{arg}_1,\ldots,\mathrm{arg}_r)$ with
$f_t\in\mathcal{F}$, where $\mathcal{F}$ is a fixed tool library described in
Appendix~\ref{app:tool_library}. The library includes typed operations such as filtering, joining,
aggregation, and intermediate-variable manipulation, \etc. The symbolic executor evaluates the tool calls against the database and returns compact
typed observations. These observations are controlled intermediate states rather than serialized full
tables, and can be consumed by subsequent tool calls.

\xhdr{Why Chain-of-Execution}
Existing table-reasoning approaches employ intermediate representations, such as textual rationales, symbolic CoT, program-of-thought prompting, and Text2SQL~\cite{wu2025tablebench}. While these approaches improve reasoning interpretability or executability, they often lack explicit supervision over schema grounding and intermediate execution decisions. For instance, conventional one-shot Text2SQL generates a complete program before execution, making it difficult to distinguish errors arising from incorrect schema selection, relational paths, or operation choices. In contrast, CoE explicitly couples schema-region selection with executable tool calls, enabling structured supervision and fine-grained optimization of schema alignment, execution validity, and answer correctness. This distinction is orthogonal to the execution language, as SQL could itself serve as a tool within CoE. By combining explicit schema grounding with structure-aware post-training, CoE enables verifiable, multi-step reasoning without repeatedly serializing raw table rows into the LLM context.

\subsection{Training Stages}\label{sec:training}
\subsubsection{Supervised Fine-Tuning}
\xhdr{Teacher Trace Generation}
We use a strong teacher model to generate candidate CoE annotations. The teacher receives a structured prompt containing the question, the database schema, foreign-key constraints, the complete tool-library specification, and an in-context example illustrating the required \texttt{<GRAPH>} and \texttt{<TOOL>} format. The training annotation for each example
consists of a pair $(S_{\mathrm{gold}},A_{\mathrm{gold}})$, where $S_{\mathrm{gold}}$ is the minimal set of
schema elements required to answer the question, and $A_{\mathrm{gold}}=(a_1,\ldots,a_m)$ is an
optimal executable tool sequence. We validate and retain a trace only if it parses into valid tool calls, executes without runtime errors, and produces the correct final answer. This validation step filters out traces with hallucinated columns, incorrect function arguments, or inconsistent intermediate dependencies. 

\xhdr{Training Objective}
We first warm up the model with supervised fine-tuning to produce parseable and executable CoE traces. We jointly train the graph encoder and the language model with a standard next-token prediction loss over the target response tokens. Through the supervised \texttt{<GRAPH>} block, gradients are routed back to the graph encoder, shaping the pooled schema tokens to be most beneficial for LLM planning and execution~\cite{lester2021power,perozzi2024letgraphtalkingencoding}. Executor observations, when included in rollouts, are treated as external context rather than supervised targets. Conceptually, execution interleaves model-generated actions with executor-generated observations.

\subsubsection{Reinforcement Learning with Structured Rewards}\label{RL}
Following SFT, we further refine the CoE policy through reinforcement learning. For each prompt $x=(q,\mathcal{D})$, the policy samples a trajectory $\tau=(S_{\mathrm{pred}}, a_1,o_1,\ldots,a_m,o_m,y)$, where $S_{\mathrm{pred}}$ is the selected schema region, $a_t$ is the $t$-th tool call, $o_t$ is the corresponding executor observation, and $y$ is the final answer. Our reward is designed to align the trajectory with three objectives: answer correctness, schema grounding, and executable yet concise tool use.

\xhdr{Answer Correctness}
A necessary condition for receiving any structured reward is that the rollout yields the correct final answer. Let $y^*$ denote the ground-truth answer and $\hat{y}(\tau)$ denote the answer decoded from $\tau$. 
We define a binary answer gate:
$R_{\mathrm{ans}}(\tau)=\mathbbm{1}[\hat{y}(\tau)=y^*].$
This gate prevents trajectories with plausible schema selections or executable actions from receiving structured reward when they ultimately answer incorrectly.

\xhdr{Schema Alignment}
Conditioned on answer correctness, the schema reward measures whether the model queries the appropriate schema regions during reasoning. Let $S_{\mathrm{pred}}$ and $S_{\mathrm{gold}}$ denote the sets of schema regions accessed by the predicted and gold traces, respectively. Precision $P = |S_{\mathrm{pred}} \cap S_{\mathrm{gold}}| / |S_{\mathrm{pred}}|$ captures the proportion of predicted regions that are relevant, while recall $R = |S_{\mathrm{pred}} \cap S_{\mathrm{gold}}| / |S_{\mathrm{gold}}|$ captures coverage of the gold regions. The schema reward is then defined as their harmonic mean, $R_{\mathrm{sch}}(\tau) = 2PR/(P+R)$. This F1-based formulation imposes symmetric penalties on hallucinated regions (low $P$) and omitted regions (low $R$).

\xhdr{Function Consistency}
Beyond identifying the correct regions, the emitted tool calls must be syntactically valid and executable. Let $A_{\tau}=(a_1,\ldots,a_m)$ denote the tool-call sequence in $\tau$. We define $R_{\mathrm{fn}}(\tau)=\mathbbm{1}[\mathrm{Verifier}(A_{\tau},\mathcal{D})=\mathrm{True}]$, where the verifier asserts that every function invocation in the trace executes without error.

\xhdr{Length Regularization}
To discourage unnecessarily short or verbose trajectories, we regularize the number of generated tool calls against the gold action sequence. 
Let $A_{\mathrm{gold}}=(a_1^*,\ldots,a_{m^*}^*)$ denote the gold tool-call sequence, with $m^*=|A_{\mathrm{gold}}|$. 
For a sampled trajectory $\tau$ with $m=|A_{\tau}|$ actions, we define $C_{\mathrm{len}}(\tau)=\alpha\max(0,\,m-m^*)+\beta\max(0,\,m^*-m)$ with $\beta>\alpha$. The asymmetry encodes the prior that omitting a necessary reasoning step ($m < m^*$) incurs greater risk than appending a redundant one ($m>m^*$). This formulation induces a preferred operating regime in trajectory length: no shorter than the gold trace, and no longer than necessary.

\xhdr{Composite Reward}
Assembling the above components, the reward for a trajectory $\tau$ is
\begin{equation}\label{eq:reward}
    R(\tau)=R_{\mathrm{ans}}(\tau)\cdot\bigl(\lambda_{\mathrm{sch}} R_{\mathrm{sch}}(\tau)+\lambda_{\mathrm{fn}} R_{\mathrm{fn}}(\tau)\bigr)-C_{\mathrm{len}}(\tau),
\end{equation}
where $\lambda_{\mathrm{sch}}$ and $\lambda_{\mathrm{fn}}$ control the relative importance of schema alignment and function consistency. The multiplicative coupling with $R_{\mathrm{ans}}$ ensures that structured sub-rewards activate only upon answer correctness, while $C_{\mathrm{len}}$ applies unconditionally to regularize trace length irrespective of correctness.

\xhdr{Policy Optimization}
We optimize the policy with Group Relative Policy Optimization (GRPO)~\citep{shao2024deepseekmath}. 
For each prompt $x$, we sample a group of $G$ trajectories $\{\tau_i\}_{i=1}^G$ from the current policy and compute their rewards using Eq.~\ref{eq:reward}. The training objective is
\vspace{-0.3cm}\begin{equation}\label{eq:grpo}
    \max_\theta \; \frac{1}{G}\sum_{i=1}^{G} \min\!\bigl(r_i(\theta)\,A_i,\; \mathrm{clip}(r_i(\theta),\, 1{-}\epsilon,\, 1{+}\epsilon)\,A_i\bigr) - \beta_{\mathrm{kl}}\,\mathrm{KL}\!\bigl(\pi_\theta \,\|\, \pi_{\mathrm{ref}}\bigr), 
\end{equation}
where $\pi_{\mathrm{ref}}$ denotes the reference policy, $A_i$ is the group-normalized advantage, and $r_i$ is the importance ratio. The KL regularization anchors the learned policy to the reference, preserving the structured reasoning capabilities acquired during the supervised fine-tuning stage. 

\section{Experiments}\label{sec:experiments}

\begin{table}[t]
\centering
\caption{Accuracy (\%) comparison on single-table and multi-table reasoning tasks.\color{red}}
\label{tab:main_results}
\resizebox{0.8\linewidth}{!}{
\begin{tabular}{lcccccc}
\toprule
\multirow{2}{*}{Model} & 
\multicolumn{2}{c}{\textbf{Single-table}} &
\multicolumn{4}{c}{\textbf{Multi-table (TQA)}} \\
\cmidrule(lr){2-3} \cmidrule(lr){4-7}
 & TableBench & WikiTQ & 8K & 16K & 32K & 64K \\
\midrule
\multicolumn{7}{c}{\textit{General-purpose LLMs (zero-shot with direct prompting~\citep{wu2025tablebench})}} \\
Qwen3 (8B) &39.25 & 56.78 & 51.24 & 50.86 & OOC & OOC\\
Llama3 (8B) &22.20 &49.90 &46.57 & 43.00 & 35.43& 35.86 \\
Llama3 (70B) &41.05&57.89 &62.86&57.00 &50.71 & 47.86  \\
Gemma3 (4B) & 37.82 & 52.71 & 45.75 & 43.61 & 41.03 & OOC \\
Gemma3 (12B) & 41.10 & 63.22 & 60.31 & 55.87  & 53.25 & OOC\\
Gemma3 (27B) & 45.20 & 66.93 & 65.92& 62.12  & 59.13 & OOC \\
Gemini-2.5-Pro & \textbf{53.03} & 72.02 & 72.40 & 74.18 & 70.12 & 67.25 \\
GPT-4o & 50.39 & 75.40 & \textbf{78.68}& 72.29 & 68.86 & 63.41 \\
\midrule
\multicolumn{7}{c}{\textit{Table-focused LLMs}} \\
TableLLM-7B & 31.90 & 66.30 &37.24 & 35.68  & OOC & OOC \\
TableGPT2-7B & 42.20 & 61.42 & 42.00 & 38.71 & 39.57 & 31.43 \\
\rowcolor{lightblue!60}\name (4B)  &42.15& 75.84 &70.63 & 68.94 & 69.47 & 64.70\\
\rowcolor{lightblue!60}\name (12B) &50.81& \textbf{76.88} & 75.30 & \textbf{76.83} & \textbf{73.20} & \textbf{70.56}\\
\bottomrule
\end{tabular}}\vspace{-0.3cm}
\end{table}
\xhdr{Datasets} We evaluate \name on both single-table and multi-table reasoning benchmarks. 
For single-table evaluation, we use TableBench~\citep{wu2025tablebench} and WikiTableQuestions~\citep{wikitablequestion}. For multi-table evaluation, we use TQA-Bench~\citep{qiu2024tqa}, where questions require reasoning across relational schemas with foreign-key dependencies. 
To evaluate scalability, we follow the TQA-Bench setting and report results under increasing context scales, including 8K, 16K, 32K, and 64K settings.

\xhdr{Baselines} We compare our framework, instantiated with Gemma3-4B and Gemma3-12B~\citep{team2025gemma}, against two groups of baselines: \textbf{General-Purpose LLMs:} Gemini-2.5-Pro~\citep{comanici2025gemini}, GPT-4o~\cite{gpt4}, Qwen3~\citep{yang2025qwen3}, and Gemma3~\citep{team2025gemma} and
\textbf{Table-Focused LLMs:} These models are specifically designed or fine-tuned for table-based tasks, including TableLLM~\citep{zhang2024tablellm}, TableGPT2~\citep{su2024tablegpt2}.

\xhdr{Implementation Details} We train the model with a two-stage procedure. 
In the supervised stage, Gemini-2.5 is used as the teacher model to generate candidate CoE traces.
We fine-tune the policy for 5 epochs with LoRA techniques and apply GRPO~\citep{guo2025deepseek} in the RL stage. More implementation details are provided in Appendix~\ref{app:hyperparameters}.

\xhdr{Evaluation Metric} We report execution accuracy as the primary metric. 
A prediction is counted as correct only when the final answer produced by the executed trajectory exactly matches the ground truth. For methods that do not explicitly generate tool trajectories, we evaluate the final decoded answer under their standard evaluation protocols.

\subsection{Table Reasoning}
Table~\ref{tab:main_results} reports execution accuracy on tabular reasoning benchmarks. \name remains competitive with strong general-purpose and table-specialized baselines, indicating that the executable reasoning interface does not sacrifice performance in simpler table settings. 
The gains are more substantial on multi-table scenarios, where questions require reasoning over larger schemas and multi-hop relational dependencies. Notably, \name{} (12B) achieves the best performance on most multi-table splits, surpassing much larger general-purpose models. Crucially, while smaller baseline models and some specialized table-focused LLMs run out of context ("OOC") on larger schemas, our framework maintains stable performance. These results highlight the scalability of our schema-centric design: by avoiding raw-row serialization and planning over compact schema representations, \name can preserve both accuracy and context efficiency in complex inference.

\begin{figure}[ht] \vspace{-0.2cm}
\centering
\begin{minipage}[t]{0.48\linewidth}
\vspace{0pt}
    \centering
    \captionof{table}{Comparison of different prompting methods on single-table (TableBench) and multi-table (TQA) reasoning tasks. Execution Accuracy (\%) is reported.}
    \label{tab:prompting_comparison}
    \resizebox{\linewidth}{!}{
    \begin{tabular}{lcccc}
    \toprule
    \multirow{2}{*}{\textbf{Method}} 
    & \multicolumn{2}{c}{\textbf{Gemma3-4B}} 
    & \multicolumn{2}{c}{\textbf{Gemma3-12B}} \\
    \cmidrule(lr){2-3} \cmidrule(lr){4-5}
    & \textbf{Single} & \textbf{Multi.} 
    & \textbf{Single} & \textbf{Multi.} \\
    \midrule
    Direct Prompting (\textbf{DP}) & 27.95 & 45.75 & 41.19 & 60.3 \\
    Textual CoT (\textbf{TCoT}) & 41.05 & 49.29 & \textbf{45.24} & 62.0 \\
    Symbolic CoT (\textbf{SCoT}) & 31.43 & 50.13 & 43.13 & 61.8 \\
    Program-of-Thoughts (\textbf{PoT}) & \textbf{38.67} & 48.77 & 41.66 & 60.9 \\
    Chain-of-Execution (\textbf{CoE}) & 37.24 & \textbf{53.60} & 42.76 & \textbf{62.1} \\
    \bottomrule
    \end{tabular}}
\end{minipage}\hfill
\begin{minipage}[t]{0.48\linewidth}
\vspace{0pt}
\centering
\vspace{-0.3cm}
\includegraphics[width=\linewidth]{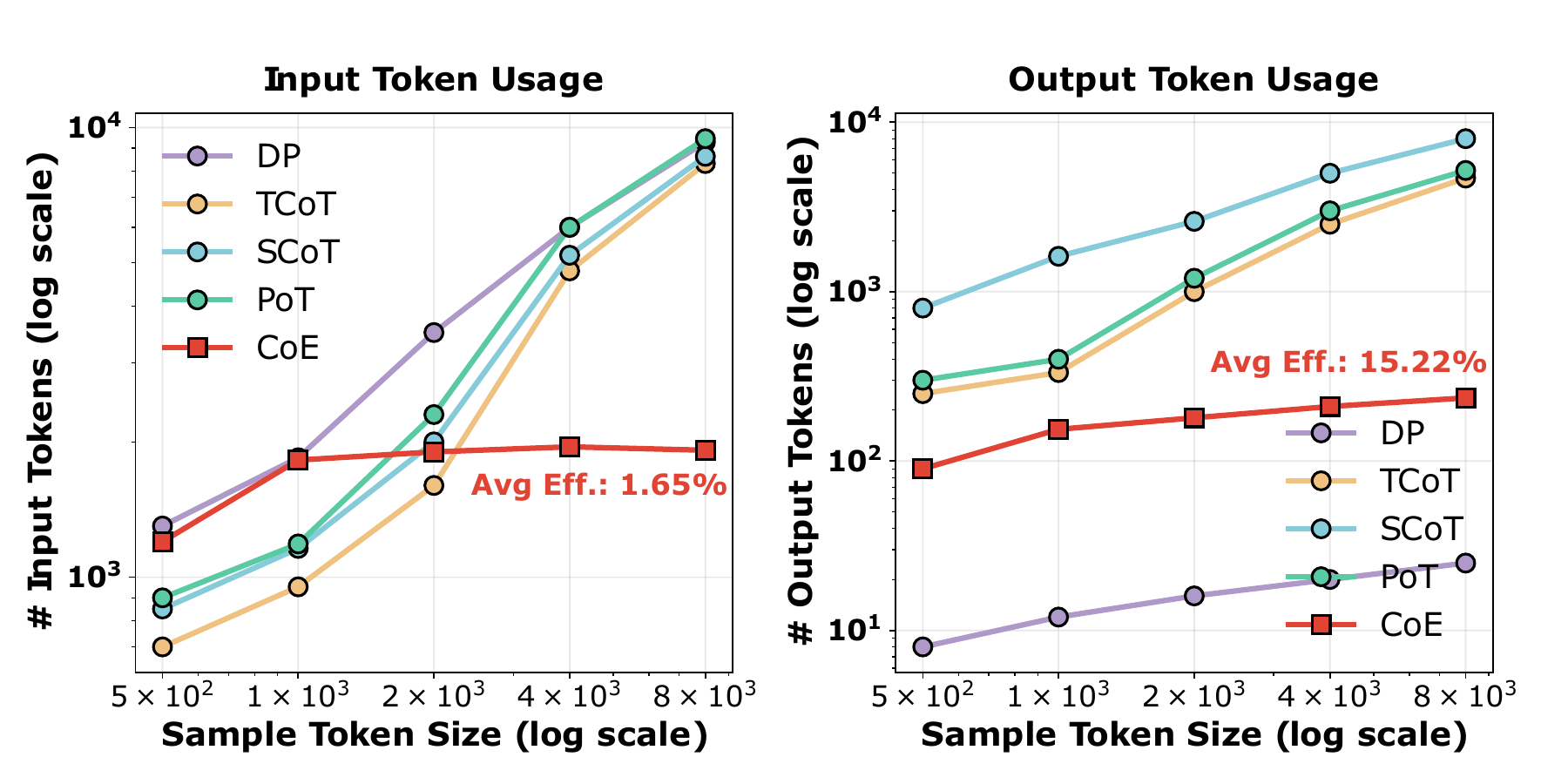}
\caption{Input (\textbf{left}) and Output (\textbf{right}) token efficiency across prompting methods.}
\label{fig:token_efficiency}
\end{minipage}
\end{figure}
\textbf{Effectiveness of CoE.}
Table~\ref{tab:prompting_comparison} compares Chain-of-Execution (CoE) with several representative prompting strategies~\cite{wu2025tablebench}. On TableBench, CoE is competitive but not always superior, which is expected since many single-table questions can be solved with relatively simple local reasoning. Its advantage emerges more clearly on TQA, where reasoning requires navigating larger relational contexts and composing multi-step operations across tables. In this setting, CoE achieves the best performance for both model sizes, indicating that an explicit executable interface becomes more beneficial as structural complexity increases. Figure \ref{fig:token_efficiency} highlights the token efficiency that underpins this scalability. 
While symbolic and program-based prompting approaches tend to produce verbose intermediate outputs that quickly exhaust the model’s context window, CoE maintains compact execution traces and controlled token growth as the table complexity increases. Focusing on generating concise yet interpretable execution plans prevents out-of-context failures and ensures stable inference even under extended contexts. This balance between brevity and structure enables CoE to operate effectively where other reasoning paradigms fail, underscoring that its true strength lies not only in achieving high accuracy but also in sustaining efficiency across large-scale, long-context tabular reasoning tasks.

\subsection{Effectiveness of Schema Tokens}
\begin{wrapfigure}{r}{0.45\textwidth}
\begin{minipage}{0.45\textwidth}
\centering \vspace{-0.5cm}
\captionof{table}{Performance by question type with and without schema tokens}
\label{tab:schema_token_effectiveness}
\resizebox{\linewidth}{!}{
\begin{tabular}{lcc}
\toprule
\textbf{Question Type} & \textbf{w/o Schema} & \textbf{w/ Schema} \\
\midrule
Lookup (single-table) & 0.70 & 0.75 ($\uparrow$ 5\%) \\
Count (single-table) & 0.65 & 0.71 ($\uparrow$ 6\%) \\
Top Select (single-table) & 0.66 & 0.72 ($\uparrow$ 6\%) \\
Aggregate (sum/avg) & 0.64 & 0.71 ($\uparrow$ 7\%) \\
\midrule
Graph Stat (structural) & 0.49 & 0.60 ($\uparrow$ 11\%) \\
Cross-table (joins) & 0.53 & 0.65 ($\uparrow$ 12\%) \\
Multi-hop (multi-table chains) & 0.55 & 0.68 ($\uparrow$ 13\%) \\
\midrule
\textbf{Overall} & \textbf{0.60} & \textbf{0.69 ($\uparrow$ 9\%)} \\
\bottomrule
\end{tabular}}
\includegraphics[width=\linewidth]{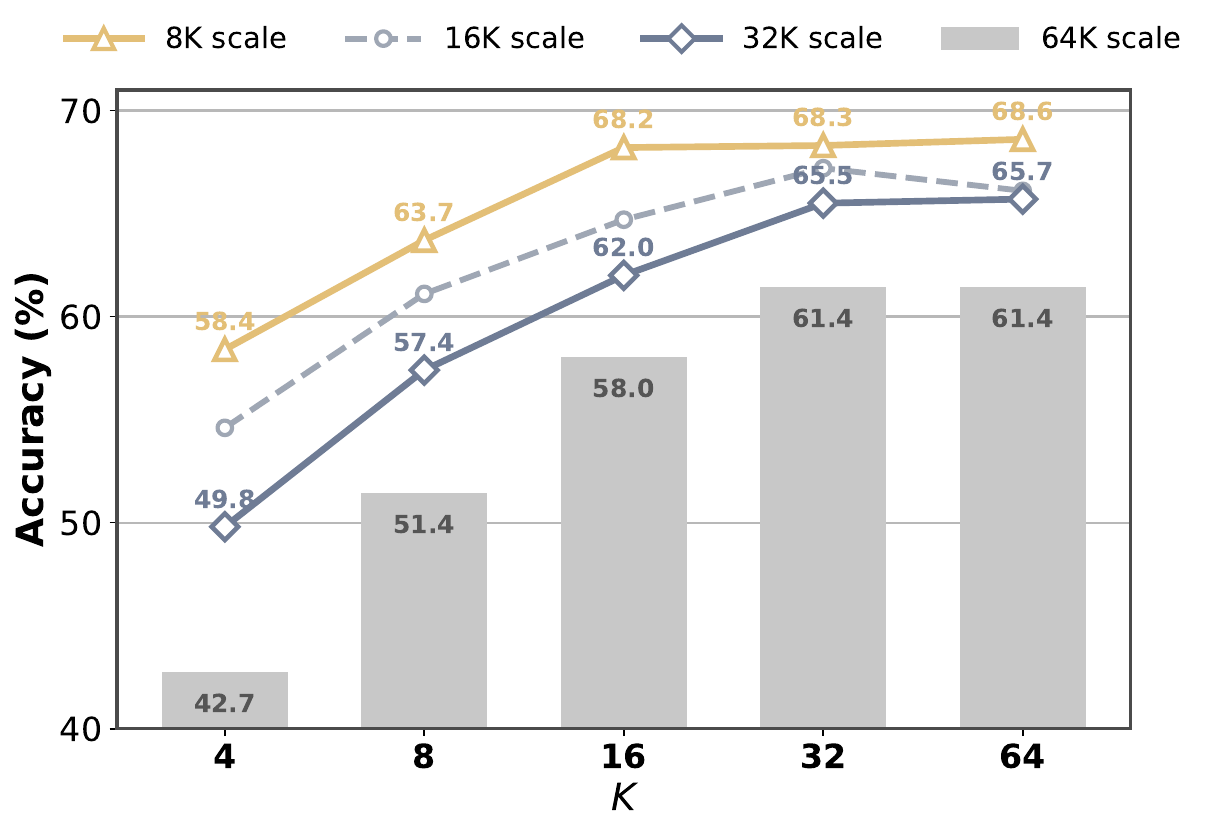}
\captionof{figure}{Effect of schema-token budget on multi-hop questions.}
\label{fig:k_scale_type}
\end{minipage}\vspace{-1cm}
\end{wrapfigure}
We evaluate the effect of schema-aware tokens across question types and schema-token budgets. As shown in Table~\ref{tab:schema_token_effectiveness}, schema tokens yield modest gains on single-table operations, but become substantially more beneficial for structurally complex questions, including graph-statistic, cross-table, and multi-hop reasoning. This indicates that explicit schema representations are most useful when the model must identify relational dependencies and navigate foreign-key paths rather than simply retrieve or aggregate values within a single table. Figure~\ref{fig:k_scale_type} further studies how the schema-token budget interacts with table scale on multi-table questions, with the corresponding analysis for other question types provided in Appendix~\ref{app:k_scale_type}. Small budgets under-represent the relevant schema structure, while larger budgets introduce redundant or distracting schema context. Performance therefore peaks around moderate budgets, suggesting a trade-off between structural coverage and token-level noise. Together, these results show that schema tokens improve not only overall accuracy, but also the model's ability to scale relational reasoning under larger and more complex database schemas.

\subsection{Robustness to Factual Conflict}
We further examine how models behave when tabular evidence conflicts with memorized world knowledge. 
We construct a factual-conflict subset from TQA-Bench by selecting questions whose answers can be plausibly inferred from commonsense, and then shuffling the answer column while keeping the rest of the table unchanged. 
This creates three evaluation settings: \textit{No Table}, where the model answers only from parametric knowledge; \textit{Gold Table}, where it receives the original table; and \textit{Disrupted Table}, where the answer column is permuted so that the table conflicts with the original commonsense answer. We report execution accuracy under these three settings on the 8K commonsense subset. To quantify how strongly a model reacts to changes in the table, we further introduce the Table-Reliance Rate (TRR). For each example, let $p^{\mathrm{no}}$ be the prediction in the No-Table setting and $p^{\mathrm{dis}}$ be the prediction under the Disrupted Table. 
On examples where the No-Table prediction is initially correct, \ie $p^{\mathrm{no}}=y$, we define $\mathrm{TRR} = \Pr\big[p^{\text{dis}} \neq p^{\text{no}} \,\big|\, p^{\text{no}} = y\big]$.
TRR therefore isolates whether the model changes a reliable knowledge-based answer after observing perturbed tabular evidence. A higher TRR indicates stronger responsiveness to the provided table, while the Gold$\rightarrow$Disrupted accuracy drop measures the loss in predictive correctness caused by conflicts between contextual evidence and the model's parametric knowledge.

\begin{figure}[ht]
\centering
\begin{minipage}[t]{0.6\linewidth}
\vspace{0pt}
\centering
\captionof{table}{Accuracy (\%) under No Table, Gold Table, and Disrupted Table, and Table-Reliance Rate (TRR) on TQA-Bench commonsense subset (8K)}\label{tab:faithfulness}
\resizebox{\linewidth}{!}{
\begin{tabular}{lcclc}
\toprule
\textbf{Model} & \textbf{No Table} & \textbf{Gold Table} & \textbf{Disrupted Table}  & \textbf{TRR}\\
\midrule
DeepSeek-R1            & 53.2 & \textbf{83.2} & \textbf{75.1} ($-8.1\downarrow$) & 68.3 \\
Gemini-2.5-Pro         & 56.4 & 81.6 & 74.7 ($-6.9\downarrow$)   & 70.1 \\
GPT-4o                 & \textbf{57.9} & 78.9 & 72.2 ($-6.7\downarrow$)  & 69.4 \\
GPT-oss-20B            & 49.5 & 75.6 & 61.3 ($-14.3\downarrow$) & 55.2 \\
Gemma3-12B             & 45.6 & 69.8 & 58.0 ($-11.8\downarrow$)  & 57.8 \\
\name (12B) & 52.7 & 79.9 & 74.5 ($-5.4\downarrow$)  & \textbf{78.6} \\
\bottomrule
\end{tabular}}
\end{minipage}\hfill
\begin{minipage}[t]{0.36\linewidth}
\vspace{0pt}
\centering
\includegraphics[width=\linewidth]{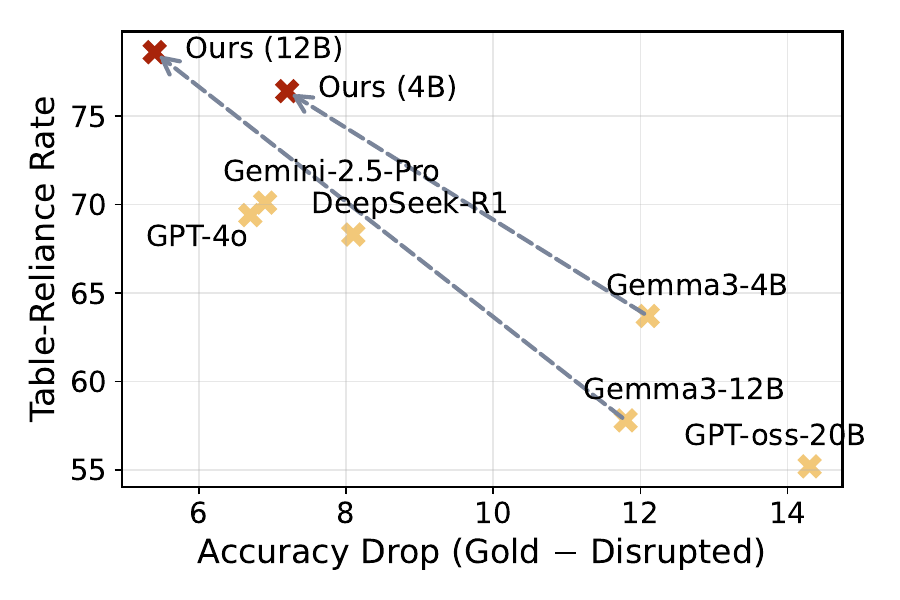}\vspace{-0.3cm}
\caption{Accuracy drop vs. table-reliance rate across models.}
\label{fig:model_scattering}
\end{minipage}\vspace{-0.7cm}
\end{figure}
\xhdr{Analysis} 
Table~\ref{tab:faithfulness} shows that all models improve substantially from \textit{No Table} to \textit{Gold Table}, indicating that explicit tabular evidence is useful when it is consistent with prior knowledge. 
However, the \textit{Disrupted Table} setting reveals a more nuanced behavior: high gold-table accuracy alone does not imply faithful conditioning on the current database. 
Some models suffer large Gold$\rightarrow$Disrupted drops while also having low TRR (\eg GPT-oss-20B, Gemma3-12B), suggesting that they become unreliable under conflict and do not consistently update their predictions in response to table changes. 
Figure~\ref{fig:model_scattering} visualizes this trade-off between robustness and table reliance. 
Models in the lower-right region exhibit both large degradation and weak table responsiveness, whereas the desirable region is toward the upper-left, with smaller disruption-induced drops and higher TRR. \name{} falls closest to this desirable region, maintaining competitive Gold-Table accuracy while achieving the smallest accuracy drop and the highest TRR. 
Notably, both the 4B and 12B variants follow the same trend in Figure~\ref{fig:model_scattering}, suggesting that the schema-grounded training helps the model use the table as the operative evidence source, rather than treating it as auxiliary context that can be overridden by parametric priors.

\subsection{Ablation Studies on Components}
\begin{wrapfigure}{r}{0.4\textwidth}
    \centering
    \vspace{-0.6cm}
    \includegraphics[width=\linewidth]{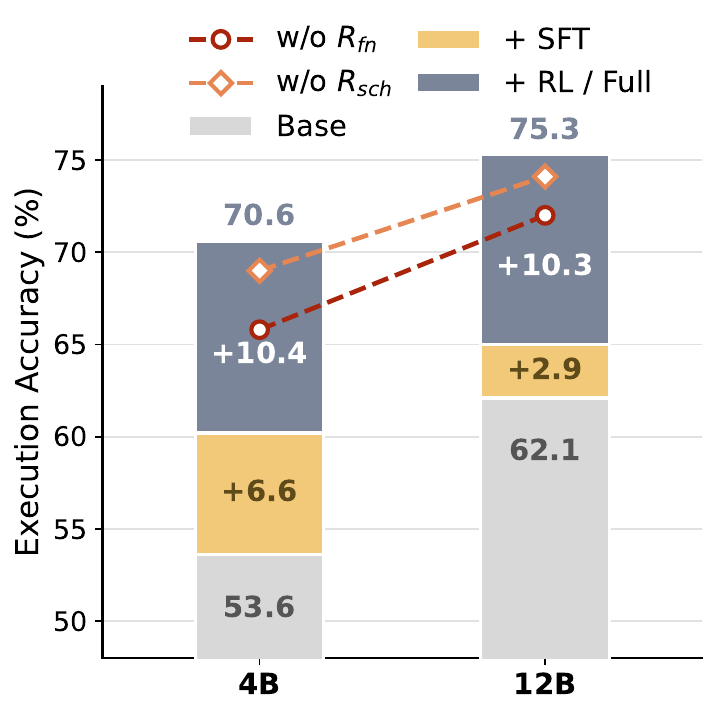}
    \caption{Ablation study showing the contribution of different training stages.}
    \label{fig:ablation}\vspace{-0.5cm}
\end{wrapfigure}
We ablate the training pipeline and structured reward components in Figure~\ref{fig:ablation}. 
Starting from the base model, we first evaluate the effect of supervised fine-tuning on CoE traces, and then compare it with the full SFT+RL training pipeline. 
We further remove the schema-region reward $R_{\mathrm{sch}}$ and the function-consistency reward $R_{\mathrm{fn}}$ from the RL objective to isolate how each reward term contributes to reliable execution.
SFT improves both model sizes over the base model, showing that supervised CoE traces effectively teach the format of schema-grounded tool use. The gain is larger for the 4B model and more limited for the 12B model, suggesting that stronger base models already possess more table-reasoning ability but still require alignment to use the CoE interface consistently. The RL stage brings a larger and more stable improvement across scales. The reward ablations further show that both structured components matter.  Removing $R_{\mathrm{sch}}$ weakens schema-region selection, while removing $R_{\mathrm{fn}}$ reduces the reliability of tool execution. 
Their degradation relative to the full model suggests that final-answer correctness alone cannot fully constrain the intermediate reasoning path. 
Overall, SFT teaches the model to imitate valid CoE traces, whereas structure-aware RL turns this format into a more reliable reasoning policy by optimizing not only the final answer, but also the validity of the schema-grounded execution process.

\section{Conclusion}
In this work, we introduced \name, a schema-centric framework for multi-table inference that separates relational planning from raw data exposure. Instead of serializing lengthy table contents into the LLM context, \name represents each database as a heterogeneous schema graph and uses Chain-of-Execution as an executable reasoning trace to produce the final answer. This design encourages not only answer correctness but also schema-region alignment, execution validity, and concise reasoning trajectories. Experiments across single-table and multi-table benchmarks show that \name improves reasoning accuracy, remains effective under large-schema settings, and achieves stronger token efficiency by avoiding raw-row exposure. Overall, our results suggest that schema-level planning and executable tool use offer a scalable and auditable path toward reliable LLM reasoning over relational data.

\newpage
\bibliographystyle{unsrt}
\bibliography{main}

@misc{openai2023gpt4,
      title={GPT-4 Technical Report}, 
      author={OpenAI},
      year={2023},
      eprint={2303.08774},
      archivePrefix={arXiv},
      primaryClass={cs.CL}
}

@article{shao2024deepseekmath,
  title={Deepseekmath: Pushing the limits of mathematical reasoning in open language models},
  author={Shao, Zhihong and Wang, Peiyi and Zhu, Qihao and Xu, Runxin and Song, Junxiao and Bi, Xiao and Zhang, Haowei and Zhang, Mingchuan and Li, YK and Wu, Y and others},
  journal={arXiv preprint arXiv:2402.03300},
  year={2024}
}

@article{wen2025light,
  title={Light-r1: Curriculum sft, dpo and rl for long cot from scratch and beyond},
  author={Wen, Liang and Cai, Yunke and Xiao, Fenrui and He, Xin and An, Qi and Duan, Zhenyu and Du, Yimin and Liu, Junchen and Tang, Lifu and Lv, Xiaowei and others},
  journal={arXiv preprint arXiv:2503.10460},
  year={2025}
}

@article{zhong2017seq2sql,
  title={Seq2sql: Generating structured queries from natural language using reinforcement learning},
  author={Zhong, Victor and Xiong, Caiming and Socher, Richard},
  journal={arXiv preprint arXiv:1709.00103},
  year={2017}
}

@article{aly2021feverous,
  title={Feverous: Fact extraction and verification over unstructured and structured information},
  author={Aly, Rami and Guo, Zhijiang and Schlichtkrull, Michael and Thorne, James and Vlachos, Andreas and Christodoulopoulos, Christos and Cocarascu, Oana and Mittal, Arpit},
  journal={arXiv preprint arXiv:2106.05707},
  year={2021}
}

@article{nan2022fetaqa,
  title={FeTaQA: Free-form table question answering},
  author={Nan, Linyong and Hsieh, Chiachun and Mao, Ziming and Lin, Xi Victoria and Verma, Neha and Zhang, Rui and Kry{\'s}ci{\'n}ski, Wojciech and Schoelkopf, Hailey and Kong, Riley and Tang, Xiangru and others},
  journal={Transactions of the Association for Computational Linguistics},
  volume={10},
  pages={35--49},
  year={2022},
  publisher={MIT Press One Broadway, 12th Floor, Cambridge, Massachusetts 02142, USA~…}
}

@article{feng2025reasoning,
  title={Reasoning does not necessarily improve role-playing ability},
  author={Feng, Xiachong and Dou, Longxu and Kong, Lingpeng},
  journal={arXiv preprint arXiv:2502.16940},
  year={2025}
}

@article{cuadron2025danger,
  title={The Danger of Overthinking: Examining the Reasoning-Action Dilemma in Agentic Tasks},
  author={Cuadron, Alejandro and Li, Dacheng and Ma, Wenjie and Wang, Xingyao and Wang, Yichuan and Zhuang, Siyuan and Liu, Shu and Schroeder, Luis Gaspar and Xia, Tian and Mao, Huanzhi and others},
  journal={arXiv preprint arXiv:2502.08235},
  year={2025}
}

@article{chen2024not,
  title={Do not think that much for 2+ 3=? on the overthinking of o1-like llms},
  author={Chen, Xingyu and Xu, Jiahao and Liang, Tian and He, Zhiwei and Pang, Jianhui and Yu, Dian and Song, Linfeng and Liu, Qiuzhi and Zhou, Mengfei and Zhang, Zhuosheng and others},
  journal={arXiv preprint arXiv:2412.21187},
  year={2024}
}

@article{sui2025stop,
  title={Stop overthinking: A survey on efficient reasoning for large language models},
  author={Sui, Yang and Chuang, Yu-Neng and Wang, Guanchu and Zhang, Jiamu and Zhang, Tianyi and Yuan, Jiayi and Liu, Hongyi and Wen, Andrew and Chen, Hanjie and Hu, Xia and others},
  journal={arXiv preprint arXiv:2503.16419},
  year={2025}
}

@article{yuan2025vapo,
  title={VAPO: Efficient and reliable reinforcement learning for advanced reasoning tasks},
  author={Yuan, Yufeng and Yu, Qiying and Zuo, Xiaochen and Zhu, Ruofei and Xu, Wenyuan and Chen, Jiaze and Wang, Chengyi and Fan, TianTian and Du, Zhengyin and Wei, Xiangpeng and others},
  journal={arXiv preprint arXiv:2504.05118},
  year={2025}
}

@inproceedings{zhu2024tat,
  title={TAT-LLM: A Specialized Language Model for Discrete Reasoning over Financial Tabular and Textual Data},
  author={Zhu, Fengbin and Liu, Ziyang and Feng, Fuli and Wang, Chao and Li, Moxin and Chua, Tat Seng},
  booktitle={Proceedings of the 5th ACM International Conference on AI in Finance},
  pages={310--318},
  year={2024}
}

@inproceedings{jiang-etal-2023-structgpt,
    title = "{S}truct{GPT}: A General Framework for Large Language Model to Reason over Structured Data",
    author = "Jiang, Jinhao  and
      Zhou, Kun  and
      Dong, Zican  and
      Ye, Keming  and
      Zhao, Xin  and
      Wen, Ji-Rong",
    editor = "Bouamor, Houda  and
      Pino, Juan  and
      Bali, Kalika",
    booktitle = "Proceedings of the 2023 Conference on Empirical Methods in Natural Language Processing",
    month = dec,
    year = "2023",
    address = "Singapore",
    publisher = "Association for Computational Linguistics",
    pages = "9237--9251"
}

@article{wang2024Chain-of-table,
  title={Chain-of-table: Evolving tables in the reasoning chain for table understanding},
  author={Wang, Zilong and Zhang, Hao and Li, Chun-Liang and Eisenschlos, Julian Martin and Perot, Vincent and Wang, Zifeng and Miculicich, Lesly and Fujii, Yasuhisa and Shang, Jingbo and Lee, Chen-Yu and others},
  journal={arXiv preprint arXiv:2401.04398},
  year={2024}
}

@inproceedings{cao-etal-2023-api,
    title = "{API}-Assisted Code Generation for Question Answering on Varied Table Structures",
    author = "Cao, Yihan  and
      Chen, Shuyi  and
      Liu, Ryan  and
      Wang, Zhiruo  and
      Fried, Daniel",
    editor = "Bouamor, Houda  and
      Pino, Juan  and
      Bali, Kalika",
    booktitle = "Proceedings of the 2023 Conference on Empirical Methods in Natural Language Processing",
    month = dec,
    year = "2023",
    address = "Singapore",
    publisher = "Association for Computational Linguistics",
    pages = "14536--14548",
}

@inproceedings{pasupat-liang-2015-compositional,
    title = "Compositional Semantic Parsing on Semi-Structured Tables",
    author = "Pasupat, Panupong  and
      Liang, Percy",
    editor = "Zong, Chengqing  and
      Strube, Michael",
    booktitle = "Proceedings of the 53rd Annual Meeting of the Association for Computational Linguistics and the 7th International Joint Conference on Natural Language Processing (Volume 1: Long Papers)",
    month = jul,
    year = "2015",
    address = "Beijing, China",
    publisher = "Association for Computational Linguistics",
    pages = "1470--1480"
}

@inproceedings{wu-feng-2024-protrix,
    title = "{P}ro{T}rix: Building Models for Planning and Reasoning over Tables with Sentence Context",
    author = "Wu, Zirui  and
      Feng, Yansong",
    editor = "Al-Onaizan, Yaser  and
      Bansal, Mohit  and
      Chen, Yun-Nung",
    booktitle = "Findings of the Association for Computational Linguistics: EMNLP 2024",
    month = nov,
    year = "2024",
    address = "Miami, Florida, USA",
    publisher = "Association for Computational Linguistics",
    pages = "4378--4406"
}

@article{humaneval,
  title={Evaluating large language models trained on code},
  author={Chen, Mark and Tworek, Jerry and Jun, Heewoo and Yuan, Qiming and Pinto, Henrique Ponde de Oliveira and Kaplan, Jared and Edwards, Harri and Burda, Yuri and Joseph, Nicholas and Brockman, Greg and others},
  journal={arXiv preprint arXiv:2107.03374},
  year={2021}
}

@article{mbpp,
  title={Program synthesis with large language models},
  author={Austin, Jacob and Odena, Augustus and Nye, Maxwell and Bosma, Maarten and Michalewski, Henryk and Dohan, David and Jiang, Ellen and Cai, Carrie and Terry, Michael and Le, Quoc and others},
  journal={arXiv preprint arXiv:2108.07732},
  year={2021}
}

@article{claude3,
  title={The Claude 3 Model Family: Opus, Sonnet, Haiku},
  author={Anthropic},
  year={2024}
}

@article{team2023gemini,
  title={Gemini: a family of highly capable multimodal models},
  author={Team, Gemini and Anil, Rohan and Borgeaud, Sebastian and Wu, Yonghui and Alayrac, Jean-Baptiste and Yu, Jiahui and Soricut, Radu and Schalkwyk, Johan and Dai, Andrew M and Hauth, Anja and others},
  journal={arXiv preprint arXiv:2312.11805},
  year={2023}
}

@article{shinn2024reflexion,
  title={Reflexion: Language agents with verbal reinforcement learning},
  author={Shinn, Noah and Cassano, Federico and Gopinath, Ashwin and Narasimhan, Karthik and Yao, Shunyu},
  journal={Advances in Neural Information Processing Systems},
  volume={36},
  year={2024}
}

@article{zhang2024codeagent,
  title={CodeAgent: Enhancing Code Generation with Tool-Integrated Agent Systems for Real-World Repo-level Coding Challenges},
  author={Zhang, Kechi and Li, Jia and Li, Ge and Shi, Xianjie and Jin, Zhi},
  journal={arXiv preprint arXiv:2401.07339},
  year={2024}
}

@inproceedings{li2023apibank,
  title={Api-bank: A comprehensive benchmark for tool-augmented llms},
  author={Li, Minghao and Zhao, Yingxiu and Yu, Bowen and Song, Feifan and Li, Hangyu and Yu, Haiyang and Li, Zhoujun and Huang, Fei and Li, Yongbin},
  booktitle={The 2023 Conference on Empirical Methods in Natural Language Processing},
  year={2023}
}

@inproceedings{xie2022unifiedskg,
  title={UnifiedSKG: Unifying and Multi-Tasking Structured Knowledge Grounding with Text-to-Text Language Models},
  author={Xie, Tianbao and Wu, Chen Henry and Shi, Peng and Zhong, Ruiqi and Scholak, Torsten and Yasunaga, Michihiro and Wu, Chien-Sheng and Zhong, Ming and Yin, Pengcheng and Wang, Sida I and others},
  booktitle={Proceedings of the 2022 Conference on Empirical Methods in Natural Language Processing},
  pages={602--631},
  year={2022}
}

@article{wang2024codeact,
  title={Executable code actions elicit better llm agents},
  author={Wang, Xingyao and Chen, Yangyi and Yuan, Lifan and Zhang, Yizhe and Li, Yunzhu and Peng, Hao and Ji, Heng},
  journal={arXiv preprint arXiv:2402.01030},
  year={2024}
}

@article{wu2023autogen,
  title={AutoGen: Enabling Next-Gen LLM Applications via Multi-Agent Conversation},
  author={Wu, Qingyun and Bansal, Gagan and Zhang, Jieyu and Wu, Yiran and Li, Beibin and Zhu, Erkang and Jiang, Li and Zhang, Xiaoyun and Zhang, Shaokun and Liu, Jiale and others},
  year={2023}
}

@article{wang2023mint,
  author       = {Xingyao Wang and
                  Zihan Wang and
                  Jiateng Liu and
                  Yangyi Chen and
                  Lifan Yuan and
                  Hao Peng and
                  Heng Ji},
  title        = {{MINT:} Evaluating LLMs in Multi-turn Interaction with Tools and Language
                  Feedback},
  journal      = {CoRR},
  volume       = {abs/2309.10691},
  year         = {2023},
  url          = {https://doi.org/10.48550/arXiv.2309.10691},
  doi          = {10.48550/arXiv.2309.10691},
  eprinttype    = {arXiv},
  eprint       = {2309.10691},
  bibsource    = {dblp computer science bibliography, https://dblp.org}
}

@article{wikisql,
  title={Seq2sql: Generating structured queries from natural language using reinforcement learning},
  author={Zhong, Victor and Xiong, Caiming and Socher, Richard},
  journal={arXiv preprint arXiv:1709.00103},
  year={2017}
}

@inproceedings{wikitablequestion,
  title={Compositional Semantic Parsing on Semi-Structured Tables},
  author={Pasupat, Panupong and Liang, Percy},
  booktitle={Proceedings of the 53rd Annual Meeting of the Association for Computational Linguistics and the 7th International Joint Conference on Natural Language Processing (Volume 1: Long Papers)},
  pages={1470--1480},
  year={2015}
}

@article{gpt4,
  title={Gpt-4 technical report. arxiv 2303.08774},
  author={OpenAI, R},
  journal={View in Article},
  volume={2},
  pages={13},
  year={2023}
}

@inproceedings{zhu2021tat,
  title={TAT-QA: A Question Answering Benchmark on a Hybrid of Tabular and Textual Content in Finance},
  author={Zhu, Fengbin and Lei, Wenqiang and Huang, Youcheng and Wang, Chao and Zhang, Shuo and Lv, Jiancheng and Feng, Fuli and Chua, Tat-Seng},
  booktitle={Proceedings of the 59th Annual Meeting of the Association for Computational Linguistics and the 11th International Joint Conference on Natural Language Processing (Volume 1: Long Papers)},
  pages={3277--3287},
  year={2021}
}

@article{zhang2025survey,
  title={A survey of table reasoning with large language models},
  author={Zhang, Xuanliang and Wang, Dingzirui and Dou, Longxu and Zhu, Qingfu and Che, Wanxiang},
  journal={Frontiers of Computer Science},
  volume={19},
  number={9},
  pages={199348},
  year={2025},
  publisher={Springer}
}

@article{fang2024large,
  title={Large Language Models (LLMs) on Tabular Data: Prediction, Generation, and Understanding--A Survey},
  author={Fang, Xi and Xu, Weijie and Tan, Fiona Anting and Zhang, Jiani and Hu, Ziqing and Qi, Yanjun and Nickleach, Scott and Socolinsky, Diego and Sengamedu, Srinivasan and Faloutsos, Christos},
  journal={arXiv preprint arXiv:2402.17944},
  year={2024}
}

@inproceedings{zhang-etal-2024-tablellama,
    title = "{T}able{L}lama: Towards Open Large Generalist Models for Tables",
    author = "Zhang, Tianshu  and
      Yue, Xiang  and
      Li, Yifei  and
      Sun, Huan",
    editor = "Duh, Kevin  and
      Gomez, Helena  and
      Bethard, Steven",
    booktitle = "Proceedings of the 2024 Conference of the North American Chapter of the Association for Computational Linguistics: Human Language Technologies (Volume 1: Long Papers)",
    month = jun,
    year = "2024",
    address = "Mexico City, Mexico",
    publisher = "Association for Computational Linguistics",
    pages = "6024--6044",
}

@article{zhang2024tablellm,
  title={Tablellm: Enabling tabular data manipulation by llms in real office usage scenarios},
  author={Zhang, Xiaokang and Luo, Sijia and Zhang, Bohan and Ma, Zeyao and Zhang, Jing and Li, Yang and Li, Guanlin and Yao, Zijun and Xu, Kangli and Zhou, Jinchang and others},
  journal={arXiv preprint arXiv:2403.19318},
  year={2024}
}

@inproceedings{ye2023table,
  title={Large language models are versatile decomposers: Decomposing evidence and questions for table-based reasoning},
  author={Ye, Yunhu and Hui, Binyuan and Yang, Min and Li, Binhua and Huang, Fei and Li, Yongbin},
  booktitle={Proceedings of the 46th international ACM SIGIR conference on research and development in information retrieval},
  pages={174--184},
  year={2023}
}

@inproceedings{chain-of-table,
  title={Chain-of-Table: Evolving Tables in the Reasoning Chain for Table Understanding},
  author={Wang, Zilong and Zhang, Hao and Li, Chun-Liang and Eisenschlos, Julian Martin and Perot, Vincent and Wang, Zifeng and Miculicich, Lesly and Fujii, Yasuhisa and Shang, Jingbo and Lee, Chen-Yu and others},
  booktitle={The Twelfth International Conference on Learning Representations},
  year={2024}
}

@inproceedings{lai2023ds1000,
  title={DS-1000: A natural and reliable benchmark for data science code generation},
  author={Lai, Yuhang and Li, Chengxi and Wang, Yiming and Zhang, Tianyi and Zhong, Ruiqi and Zettlemoyer, Luke and Yih, Wen-tau and Fried, Daniel and Wang, Sida and Yu, Tao},
  booktitle={International Conference on Machine Learning},
  pages={18319--18345},
  year={2023},
  organization={PMLR}
}

@article{liu2023lost,
  author       = {Nelson F. Liu and
                  Kevin Lin and
                  John Hewitt and
                  Ashwin Paranjape and
                  Michele Bevilacqua and
                  Fabio Petroni and
                  Percy Liang},
  title        = {Lost in the Middle: How Language Models Use Long Contexts},
  journal      = {CoRR},
  volume       = {abs/2307.03172},
  year         = {2023},
  url          = {https://doi.org/10.48550/arXiv.2307.03172},
  doi          = {10.48550/arXiv.2307.03172},
  eprinttype    = {arXiv},
  eprint       = {2307.03172},
  bibsource    = {dblp computer science bibliography, https://dblp.org}
}

@inproceedings{yu2018spider,
  title={Spider: A Large-Scale Human-Labeled Dataset for Complex and Cross-Domain Semantic Parsing and Text-to-SQL Task},
  author={Yu, Tao and Zhang, Rui and Yang, Kai and Yasunaga, Michihiro and Wang, Dongxu and Li, Zifan and Ma, James and Li, Irene and Yao, Qingning and Roman, Shanelle and others},
  booktitle={Proceedings of the 2018 Conference on Empirical Methods in Natural Language Processing},
  pages={3911--3921},
  year={2018}
}

@article{li2024bird,
  title={Can llm already serve as a database interface? a big bench for large-scale database grounded text-to-sqls},
  author={Li, Jinyang and Hui, Binyuan and Qu, Ge and Yang, Jiaxi and Li, Binhua and Li, Bowen and Wang, Bailin and Qin, Bowen and Geng, Ruiying and Huo, Nan and others},
  journal={Advances in Neural Information Processing Systems},
  volume={36},
  year={2024}
}

@inproceedings{yin2023arcade,
  title={Natural Language to Code Generation in Interactive Data Science Notebooks},
  author={Yin, Pengcheng and Li, Wen-Ding and Xiao, Kefan and Rao, Abhishek and Wen, Yeming and Shi, Kensen and Howland, Joshua and Bailey, Paige and Catasta, Michele and Michalewski, Henryk and others},
  booktitle={Proceedings of the 61st Annual Meeting of the Association for Computational Linguistics (Volume 1: Long Papers)},
  pages={126--173},
  year={2023}
}

@misc{yang2024sweagent,
      title={SWE-agent: Agent Computer Interfaces Enable Software Engineering Language Models},
      author={John Yang and Carlos E. Jimenez and Alexander Wettig and Kilian Lieret and Shunyu Yao and Karthik Narasimhan and Ofir Press},
      year={2024},
}

@inproceedings{yao2022react,
  title={ReAct: Synergizing Reasoning and Acting in Language Models},
  author={Yao, Shunyu and Zhao, Jeffrey and Yu, Dian and Du, Nan and Shafran, Izhak and Narasimhan, Karthik R and Cao, Yuan},
  booktitle={The Eleventh International Conference on Learning Representations},
  year={2022}
}

@misc{li2024nl2sql360,
      title={The Dawn of Natural Language to SQL: Are We Fully Ready?}, 
      author={Boyan Li and Yuyu Luo and Chengliang Chai and Guoliang Li and Nan Tang},
      year={2024},
      eprint={2406.01265},
      archivePrefix={arXiv},
      primaryClass={id='cs.DB' full_name='Databases' is_active=True alt_name=None in_archive='cs' is_general=False description='Covers database management, datamining, and data processing. Roughly includes material in ACM Subject Classes E.2, E.5, H.0, H.2, and J.1.'}
}

@misc{liu2024nl2sqlsurvey,
      title={A Survey of NL2SQL with Large Language Models: Where are we, and where are we going?}, 
      author={Xinyu Liu and Shuyu Shen and Boyan Li and Peixian Ma and Runzhi Jiang and Yuyu Luo and Yuxin Zhang and Ju Fan and Guoliang Li and Nan Tang},
      year={2024},
      eprint={2408.05109},
      archivePrefix={arXiv},
      primaryClass={cs.DB},
      url={https://arxiv.org/abs/2408.05109}, 
}

@inproceedings{spider2,
  title={Spider 2.0: Evaluating Language Models on Real-World Enterprise Text-to-SQL Workflows},
  author={Lei, Fangyu and Chen, Jixuan and Ye, Yuxiao and Cao, Ruisheng and Shin, Dongchan and Hongjin, SU and SUO, ZHAOQING and Gao, Hongcheng and Hu, Wenjing and Yin, Pengcheng and others},
  booktitle={The Thirteenth International Conference on Learning Representations},
  year={2024}
}

@article{guo2025deepseek,
  title={Deepseek-r1: Incentivizing reasoning capability in llms via reinforcement learning},
  author={Guo, Daya and Yang, Dejian and Zhang, Haowei and Song, Junxiao and Zhang, Ruoyu and Xu, Runxin and Zhu, Qihao and Ma, Shirong and Wang, Peiyi and Bi, Xiao and others},
  journal={arXiv preprint arXiv:2501.12948},
  year={2025}
}

@inproceedings{yang2024synthesizing,
  title={Synthesizing Text-to-SQL Data from Weak and Strong LLMs},
  author={Yang, Jiaxi and Hui, Binyuan and Yang, Min and Yang, Jian and Lin, Junyang and Zhou, Chang},
  booktitle={Proceedings of the 62nd Annual Meeting of the Association for Computational Linguistics (Volume 1: Long Papers)},
  pages={7864--7875},
  year={2024}
}

@inproceedings{self-instruct,
  title={Self-Instruct: Aligning Language Models with Self-Generated Instructions},
  author={Wang, Yizhong and Kordi, Yeganeh and Mishra, Swaroop and Liu, Alisa and Smith, Noah A and Khashabi, Daniel and Hajishirzi, Hannaneh},
  booktitle={Proceedings of the 61st Annual Meeting of the Association for Computational Linguistics (Volume 1: Long Papers)},
  pages={13484--13508},
  year={2023}
}

@inproceedings{magicoder,
  title={Magicoder: Empowering Code Generation with OSS-Instruct},
  author={Wei, Yuxiang and Wang, Zhe and Liu, Jiawei and Ding, Yifeng and ZHANG, LINGMING},
  booktitle={Forty-first International Conference on Machine Learning}
}

@article{cheng2022binder,
  title={Binding language models in symbolic languages},
  author={Cheng, Zhoujun and Xie, Tianbao and Shi, Peng and Li, Chengzu and Nadkarni, Rahul and Hu, Yushi and Xiong, Caiming and Radev, Dragomir and Ostendorf, Mari and Zettlemoyer, Luke and others},
  journal={arXiv preprint arXiv:2210.02875},
  year={2022}
}

@article{su2024tablegpt2,
  title={TableGPT2: A Large Multimodal Model with Tabular Data Integration},
  author={Su, Aofeng and Wang, Aowen and Ye, Chao and Zhou, Chen and Zhang, Ga and Chen, Gang and Zhu, Guangcheng and Wang, Haobo and Xu, Haokai and Chen, Hao and others},
  journal={CoRR},
  year={2024}
}

@inproceedings{wu2025tablebench,
  title={Tablebench: A comprehensive and complex benchmark for table question answering},
  author={Wu, Xianjie and Yang, Jian and Chai, Linzheng and Zhang, Ge and Liu, Jiaheng and Du, Xeron and Liang, Di and Shu, Daixin and Cheng, Xianfu and Sun, Tianzhen and others},
  booktitle={Proceedings of the AAAI Conference on Artificial Intelligence},
  volume={39},
  pages={25497--25506},
  year={2025}
}

@article{comanici2025gemini,
  title={Gemini 2.5: Pushing the frontier with advanced reasoning, multimodality, long context, and next generation agentic capabilities},
  author={Comanici, Gheorghe and Bieber, Eric and Schaekermann, Mike and Pasupat, Ice and Sachdeva, Noveen and Dhillon, Inderjit and Blistein, Marcel and Ram, Ori and Zhang, Dan and Rosen, Evan and others},
  journal={arXiv preprint arXiv:2507.06261},
  year={2025}
}

@article{team2025gemma,
  title={Gemma 3 technical report},
  author={Team, Gemma and Kamath, Aishwarya and Ferret, Johan and Pathak, Shreya and Vieillard, Nino and Merhej, Ramona and Perrin, Sarah and Matejovicova, Tatiana and Ram{\'e}, Alexandre and Rivi{\`e}re, Morgane and others},
  journal={arXiv preprint arXiv:2503.19786},
  year={2025}
}

@article{yang2025qwen3,
  title={Qwen3 technical report},
  author={Yang, An and Li, Anfeng and Yang, Baosong and Zhang, Beichen and Hui, Binyuan and Zheng, Bo and Yu, Bowen and Gao, Chang and Huang, Chengen and Lv, Chenxu and others},
  journal={arXiv preprint arXiv:2505.09388},
  year={2025}
}

@article{qiu2024tqa,
  title={Tqa-bench: Evaluating llms for multi-table question answering with scalable context and symbolic extension},
  author={Qiu, Zipeng and Peng, You and He, Guangxin and Yuan, Binhang and Wang, Chen},
  journal={arXiv preprint arXiv:2411.19504},
  year={2024}
}

@article{fey2019fast,
  title={Fast graph representation learning with PyTorch Geometric},
  author={Fey, Matthias and Lenssen, Jan Eric},
  journal={arXiv preprint arXiv:1903.02428},
  year={2019}
}

@article{wolf2019huggingface,
  title={Huggingface's transformers: State-of-the-art natural language processing},
  author={Wolf, Thomas and Debut, Lysandre and Sanh, Victor and Chaumond, Julien and Delangue, Clement and Moi, Anthony and Cistac, Pierric and Rault, Tim and Louf, R{\'e}mi and Funtowicz, Morgan and others},
  journal={arXiv preprint arXiv:1910.03771},
  year={2019}
}

@misc{perozzi2024letgraphtalkingencoding,
      title={Let Your Graph Do the Talking: Encoding Structured Data for LLMs}, 
      author={Bryan Perozzi and Bahare Fatemi and Dustin Zelle and Anton Tsitsulin and Mehran Kazemi and Rami Al-Rfou and Jonathan Halcrow},
      year={2024},
      eprint={2402.05862},
      archivePrefix={arXiv},
      primaryClass={cs.LG},
      url={https://arxiv.org/abs/2402.05862}, 
}

@inproceedings{
fatemi2024talk,
title={Talk like a Graph: Encoding Graphs for Large Language Models},
author={Bahare Fatemi and Jonathan Halcrow and Bryan Perozzi},
booktitle={The Twelfth International Conference on Learning Representations},
year={2024},
url={https://openreview.net/forum?id=IuXR1CCrSi}
}

@inproceedings{sanford_understanding_transformers_graphs,
 author = {Sanford, Clayton and Fatemi, Bahare and Hall, Ethan and Tsitsulin, Anton and Kazemi, Mehran and Halcrow, Jonathan and Perozzi, Bryan and Mirrokni, Vahab},
 booktitle = {Advances in Neural Information Processing Systems},
 doi = {10.52202/079017-2490},
 editor = {A. Globerson and L. Mackey and D. Belgrave and A. Fan and U. Paquet and J. Tomczak and C. Zhang},
 pages = {78320--78370},
 publisher = {Curran Associates, Inc.},
 title = {Understanding Transformer Reasoning Capabilities via Graph Algorithms},
 url = {https://proceedings.neurips.cc/paper_files/paper/2024/file/8f395480c04ac6dfb2c2326a639df88e-Paper-Conference.pdf},
 volume = {37},
 year = {2024}
}

@inproceedings{lester2021power,
  title={The power of scale for parameter-efficient prompt tuning},
  author={Lester, Brian and Al-Rfou, Rami and Constant, Noah},
  booktitle={Proceedings of the 2021 conference on empirical methods in natural language processing},
  pages={3045--3059},
  year={2021}
}

@inproceedings{wang2019heterogeneous,
  title={Heterogeneous graph attention network},
  author={Wang, Xiao and Ji, Houye and Shi, Chuan and Wang, Bai and Ye, Yanfang and Cui, Peng and Yu, Philip S},
  booktitle={The world wide web conference},
  pages={2022--2032},
  year={2019}
}

@article{schulman2017proximal,
  title={Proximal policy optimization algorithms},
  author={Schulman, John and Wolski, Filip and Dhariwal, Prafulla and Radford, Alec and Klimov, Oleg},
  journal={arXiv preprint arXiv:1707.06347},
  year={2017}
}
\newpage
\appendix
\onecolumn
\section{Full Tool Library Specification}
\label{app:tool_library}

Table~\ref{tab:tool_library_full} gives the complete symbolic function library used by the Chain-of-Execution executor. The library is intentionally small: each function implements one typed table operation, and tool outputs are passed to later calls as Python objects rather than re-serialized as long textual contexts.

\begin{table}[h]
\centering
\caption{Complete Chain-of-Execution tool library.}
\label{tab:tool_library_full}
\tiny
\renewcommand{\arraystretch}{0.92}
\resizebox{\textwidth}{!}{
\begin{tabular}{p{0.55\textwidth}p{0.12\textwidth}p{0.3\textwidth}}
\toprule
\textbf{Function signature} & \textbf{Return type} & \textbf{Description} \\
\midrule
\fname{query\_data}\texttt{(data: DataFrames, table\_name: str, filters: Dict[str, Any])} 
& \texttt{List[Record]} 
& Retrieve rows from one table using equality filters. \\

\fname{apply\_filters}\texttt{(df: pd.DataFrame, conditions: Optional[List[Condition]])} 
& \texttt{pd.DataFrame} 
& Apply conjunctive filters with operators \texttt{==}, \texttt{!=}, \texttt{<}, \texttt{>}, \texttt{<=}, \texttt{>=}, \texttt{in}, and \texttt{notin}. \\

\fname{find\_record\_by\_extreme}\texttt{(data: List[Record], column: str, mode: str)} 
& \texttt{Optional[Record]} 
& Return the record with the minimum or maximum value in a list of records. \\

\fname{find\_extreme\_row}\texttt{(df: pd.DataFrame, column: str, mode: str, filters: Optional[List[Condition]])} 
& \texttt{pd.Series} 
& Return the row with the minimum or maximum value after optional filtering. \\

\fname{get\_value\_from\_record}\texttt{(record: Record, column: str)} 
& \texttt{Any} 
& Extract a single field from a dictionary record. \\

\fname{count\_records}\texttt{(data: Union[List[Record], pd.DataFrame])} 
& \texttt{int} 
& Count records in a list or rows in a DataFrame. \\

\fname{most\_frequent\_values}\texttt{(df: pd.DataFrame, column: str, filters: Optional[List[Condition]])} 
& \texttt{List[Any]} 
& Return all values tied for highest frequency in a column. \\

\fname{average\_of}\texttt{(data: Union[List[Record], pd.DataFrame], value\_column: str, filters: Optional[List[Condition]])} 
& \texttt{float} 
& Compute the numeric mean of a column after optional filtering. \\

\fname{average\_of\_difference}\texttt{(df: pd.DataFrame, col\_a: str, col\_b: str, filters: Optional[List[Condition]])} 
& \texttt{float} 
& Compute the mean row-wise difference \texttt{col\_a - col\_b}. \\

\fname{sum\_of}\texttt{(data: Union[List[Record], pd.DataFrame], value\_column: str, filters: Optional[List[Condition]])} 
& \texttt{float} 
& Compute the numeric sum of a column after optional filtering. \\

\fname{min\_of}\texttt{(data: Union[List[Record], pd.DataFrame], value\_column: str, filters: Optional[List[Condition]])} 
& \texttt{Any} 
& Compute the minimum value of a column, preferring numeric comparison when possible. \\

\fname{max\_of}\texttt{(data: Union[List[Record], pd.DataFrame], value\_column: str, filters: Optional[List[Condition]])} 
& \texttt{Any} 
& Compute the maximum value of a column, preferring numeric comparison when possible. \\

\fname{correlation\_between}\texttt{(df: pd.DataFrame, col\_x: str, col\_y: str, filters: Optional[List[Condition]])} 
& \texttt{float} 
& Compute Pearson correlation between two columns after optional filtering. \\

\fname{difference\_between\_means\_by\_group}\texttt{(df: pd.DataFrame, value\_column: str, group\_column: str, group\_a: Any, group\_b: Any, filters: Optional[List[Condition]])} 
& \texttt{float} 
& Compute the difference between two group means. \\

\fname{difference\_between\_two\_rows}\texttt{(df: pd.DataFrame, value\_column: str, id\_column: str, id\_a: Any, id\_b: Any)} 
& \texttt{float} 
& Compute the difference between two identified row values. \\

\fname{groupby\_aggregate}\texttt{(df: pd.DataFrame, group\_cols: List[str], value\_col: str, agg: str)} 
& \texttt{pd.DataFrame} 
& Group by one or more columns and aggregate with \texttt{sum}, \texttt{mean}, or \texttt{count}. \\

\fname{join\_tables}\texttt{(data: DataFrames, left\_table: str, right\_table: str, left\_on: Union[str, List[str]], right\_on: Union[str, List[str]], how: str)} 
& \texttt{pd.DataFrame} 
& Merge two database tables on specified key columns. \\

\bottomrule
\end{tabular}}
\renewcommand{\arraystretch}{1.0}
\end{table}
\section{Prompt Examples}\label{app:coe_example}
\begin{tcolorbox}[
    colback=gray!5,
    colframe=gray!10,
    coltitle=black,
    title={\textbf{An illustrative example of instruction.}},
    label=instruction,
    breakable
]
\scriptsize
\begin{verbatim}
Your goal is to generate sequential reasoning steps using the provided functions
within the <TOOL> and </TOOL> tags, and include the minimal subgraph of tables
and columns that answers the question within the <GRAPH> and </GRAPH> tags.

Available Python Tools:
- query_data(data, table_name, filters):
    Purpose: Retrieve records from a specific table using equality filters.
    Args:
        data: Mapping[str, pd.DataFrame] - all available tables.
        table_name: str - name of table to query.
        filters: Dict[str, Any] - equality filters, e.g., {'column': value}.

- apply_filters(df, conditions):
    Purpose: Apply multiple conditional filters to a DataFrame.
    Args:
        df: pd.DataFrame - table to filter.
        conditions: List[Dict[str, Any]] - each dict has:
            {
                "column": <str>,
                "op": <str>,
                "value": <Any>
            }
        Supported operators for 'op':
            ["==", "!=", "<", ">", "<=", ">=", "in", "notin"]

......

Demo Table:
Tables = {
    'Flight': pd.DataFrame({
        'flight_id': [123, 456, 789, 101, 112],
        'flight_date': ['2025-08-12', '2025-08-12', '2025-08-12', '2025-08-13', '2025-08-13'],
        'dest': ['JFK', 'JFK', 'JFK', 'LAX', 'JFK'],
        'actual_arr_ts': ['09:15:00', '08:45:00', '10:30:00', '14:00:00', '09:05:00'],
        'carrier_id': ['UA', 'AA', 'DL', 'UA', 'AA']
    }),
    'Carriers': pd.DataFrame({
        'carrier_id': ['UA', 'AA', 'DL'],
        'carrier_name': ['United Airlines', 'American Airlines', 'Delta Air Lines']
    }),
    'Airports': pd.DataFrame({
        'airport_code': ['JFK', 'LAX'],
        'name': ['John F. Kennedy Intl', 'Los Angeles Intl'],
        'city': ['New York', 'Los Angeles']
    })
}

Relationships:
    Flights.carrier_id <-> Carriers.carrier_id
    Flights.dest <-> Airports.airport_code
    
Expected Output Format for the question:
"Which airline operated the earliest flight arriving at JFK on 2025-08-12?":

<GRAPH>
{'Flight': ['flight_date', 'dest', 'actual_arr_ts', 'carrier_id'],
 'Carriers': ['carrier_id', 'carrier_name']}
</GRAPH>
<TOOL>
Step 1: filtered_flights = query_data(data=Tables, table_name='Flight',
            filters={'flight_date': '2025-08-12', 'dest': 'JFK'})
Step 2: earliest_flight = find_record_by_extreme(data=filtered_flights,
            column='actual_arr_ts', mode='min')
Step 3: carrier_id = get_value_from_record(record=earliest_flight, column='carrier_id')
Step 4: carrier_info = query_data(data=Tables, table_name='Carriers',
            filters={'carrier_id': carrier_id})
Step 5: carrier_name = get_value_from_record(record=carrier_info[0],
            column='carrier_name')
</TOOL>

Now, given the question, generate the minimal subgraph within the <GRAPH> and </GRAPH> tags,
and the expected reasoning steps within the <TOOL> and </TOOL> tags.

Question: Which airline has the most flights arriving at JFK on 2025-08-12?
\end{verbatim}
\end{tcolorbox}
\noindent\begin{minipage}{\textwidth}
\captionof{figure}{An illustrative example of instruction.}\label{fig:instruction}
\end{minipage}

\section{Additional Qualitative Examples}
\label{app:qualitative_examples}

We present three representative traces from the TQA validation split. The observations are the compact executor summaries returned after each call, which is the same typed feedback used during execution-aware evaluation.

\xhdr{Single-table success} The question asks for a key-based lookup in one table.
\begin{tcolorbox}[colback=gray!5,colframe=gray!10,breakable]
\scriptsize
\begin{verbatim}
Question:
What is the kingdom of the record in
global_biod_species_occ_endemism_and_small_range where species is
Aerangis hariotiana?

Selected schema subgraph:
{'global_biod_species_occ_endemism_and_small_range': ['species', 'kingdom']}

Tool calls and observations:
Step 1: records = query_data(
    data=Tables,
    table_name='global_biod_species_occ_endemism_and_small_range',
    filters={'species': 'Aerangis hariotiana'})
Observation: List[Dict] with 1 records

Step 2: answer = get_value_from_record(record=records[0], column='kingdom')
Observation: str(Plantae)

Final answer: Plantae
\end{verbatim}
\end{tcolorbox}

\xhdr{Multi-hop success} This example requires following a foreign-key edge from an occurrence table to an extinction-risk table before selecting the target attribute.
\begin{tcolorbox}[colback=gray!5,colframe=gray!10,breakable]
\scriptsize
\begin{verbatim}
Question:
For the global_biod_species_occ_endemism_and_small_range record where
species is Aerangis hariotiana, what is the related
global_biod_species_extinction_risks.popden?

Selected schema subgraph:
{'global_biod_species_occ_endemism_and_small_range': ['species'],
 'global_biod_species_extinction_risks': ['species', 'popden']}

Schema edge:
global_biod_species_occ_endemism_and_small_range.species
    -> global_biod_species_extinction_risks.species

Tool calls and observations:
Step 1: child_records = query_data(
    data=Tables,
    table_name='global_biod_species_occ_endemism_and_small_range',
    filters={'species': 'Aerangis hariotiana'})
Observation: List[Dict] with 1 records

Step 2: fk_value = get_value_from_record(record=child_records[0], column='species')
Observation: str(Aerangis hariotiana)

Step 3: parent_records = query_data(
    data=Tables,
    table_name='global_biod_species_extinction_risks',
    filters={'species': fk_value})
Observation: List[Dict] with 1 records

Step 4: answer = get_value_from_record(record=parent_records[0], column='popden')
Observation: str(4888.07173012723)

Final answer: 4888.07173012723
\end{verbatim}
\end{tcolorbox}

\xhdr{Failure case} The model executes a syntactically valid trace, but it selects the wrong table and column. This is a semantic schema-selection error rather than an API failure.
\begin{tcolorbox}[colback=gray!5,colframe=gray!10,breakable]
\scriptsize
\begin{verbatim}
Question:
What is the maximum value of result in the lab_results table?

Gold schema subgraph:
{'lab_results': ['result']}

Predicted schema subgraph:
{'stations': ['station_id']}

Predicted tool calls and observations:
Step 1: records = query_data(data=Tables, table_name='stations', filters={})
Observation: List[Dict] with 36 records

Step 2: answer = min_of(data=records, value_column='station_id')
Observation: int64(440)

Predicted answer: 440
Gold answer: < R.L.

Annotation:
The trace is executable but follows the wrong schema region. The model replaces
lab_results.result with stations.station_id and also changes the requested
maximum operation into a minimum operation. The resulting answer is therefore
well-formed but unsupported by the question.
\end{verbatim}
\end{tcolorbox}

\section{Detailed Hyperparameter and Training Configuration}
\label{app:hyperparameters}

We train \name on the Gemma-3 model family (4B and 12B parameter variants) using a two-stage pipeline consisting of supervised fine-tuning followed by reinforcement learning. The schema encoder employs a heterogeneous Graph Attention Network (GAT) that operates over table and column nodes connected by three edge types: \texttt{belongs\_to} (linking columns to their parent tables), \texttt{has\_column} (the inverse relation), and \texttt{fk\_link} (representing foreign key constraints between tables). The GNN consists of two layers with 256 hidden dimensions and produces 512-dimensional output embeddings for each node. We use four attention heads with a dropout rate of 0.1 to prevent overfitting on smaller schema graphs. These node embeddings are then pooled into $K=16$ schema tokens via learnable-query cross-attention, which dynamically selects the most relevant structural information conditioned on the input question.

For supervised fine-tuning, we train on teacher-generated Chain-of-Execution traces produced by Gemini-2.5-Pro. Training proceeds for 10 epochs using the AdamW optimizer with a learning rate of $2\times10^{-5}$ and a cosine decay schedule with linear warmup. We employ parameter-efficient fine-tuning via LoRA with rank 16, alpha 32, and dropout 0.05, which enables efficient adaptation while preserving the backbone's pre-trained knowledge. The per-device batch size is set to 1 with gradient accumulation over 8 steps, yielding an effective batch size of 64 when distributed across 8 GPUs. The maximum sequence length is capped at 1536 tokens to accommodate the question, instruction, schema tokens, and the full reasoning trace.

The reinforcement learning stage refines the SFT checkpoint using Group Relative Policy Optimization (GRPO) for 5 epochs. We reduce the learning rate to $5\times10^{-6}$ with 50 warmup steps to ensure stable policy updates. For each training prompt, we sample 4 rollouts using temperature 0.7 and top-$p$ 0.9 to encourage diverse exploration while maintaining coherent traces. The maximum completion length is set to 768 tokens to accommodate multi-step reasoning chains. We apply a KL divergence penalty with coefficient 0.01 to prevent excessive drift from the SFT reference policy, and use a clipping parameter of 0.2 for the policy ratio. The structured reward function weights schema alignment ($\lambda_{\mathrm{sch}}$) and function consistency ($\lambda_{\mathrm{fn}}$) equally at 0.5 each, while the answer correctness weight ($\lambda_{\mathrm{ans}}$) is set to 1.0 and format compliance ($\lambda_{\mathrm{fmt}}$) to 0.1. The length cost coefficients are $\alpha=0.03$ for penalizing excess steps and $\beta=0.08$ for penalizing incomplete traces, reflecting our preference for completeness over brevity.

\section{Computational Resources and Implementation Details}
\label{app:implementation}
\xhdr{Software Stack} Our implementation builds upon the Hugging Face Transformers library~\citep{wolf2019huggingface} for model loading and tokenization. The schema encoder utilizes PyTorch Geometric~\citep{fey2019fast} for heterogeneous graph neural network operations. For efficient fine-tuning, we employ the PEFT library for LoRA adaptation and DeepSpeed ZeRO Stage 2 for distributed training optimization. The RL training loop is implemented using a custom GRPO trainer that supports batched rollout generation and advantage estimation across multiple GPUs.

\xhdr{Trace Generation} Training traces are generated using Gemini-2.5-Pro as the teacher model. For each training sample, we provide the question, database schema, and a detailed Chain-of-Execution instruction prompt. The teacher model generates step-by-step reasoning traces that are subsequently validated by executing each tool call against the actual database. Only traces that produce the correct final answer are retained for SFT training. Invalid traces (\ie those with execution errors or incorrect answers) are filtered out, resulting in approximately 95\% trace retention rate across the TQA training set.

\xhdr{Evaluation Protocol} During inference, we use greedy decoding (temperature 0.0) for deterministic evaluation. The policy first predicts a relevant schema region and then generates one tool action at a time. Each action is immediately executed, and its compact observation is appended to the policy context before the next action is generated. The final prediction is produced after the sequential interaction terminates. A prediction is marked correct if and only if the final extracted answer exactly matches the gold answer after normalization (\eg stripping whitespace, standardizing numeric formats). For benchmarks with multiple valid answer formats, we apply format-specific normalization rules before comparison.

\section{Data Processing Pipeline}
\label{app:data_processing}

\xhdr{Schema Graph Construction} For each database in TQA, we construct a heterogeneous schema graph from the SQLite metadata. Table nodes are initialized with embeddings derived from the table name tokenized by the backbone's tokenizer and projected through a linear layer. Column nodes are similarly initialized from column names, with additional type information (TEXT, INTEGER, REAL, etc.) concatenated to the name embedding. Foreign key constraints are extracted from the SQLite schema and represented as bidirectional \texttt{fk\_link} edges between the participating column nodes.

\xhdr{Question Preprocessing} Natural language questions are tokenized using the backbone model's tokenizer with a maximum length of 256 tokens. Questions exceeding this limit are truncated with a warning logged for manual inspection. The instruction prompt is prepended to each question, providing the model with the tool library specification and expected output format. The combined question-instruction sequence is then concatenated with the $K=16$ schema tokens to form the complete input.

\xhdr{Gold Trace Annotation} Each training sample includes a gold reasoning trace consisting of three components: (1) the minimal schema subgraph required to answer the question, represented as a dictionary mapping table names to lists of relevant column names; (2) a sequence of numbered tool calls with explicit variable assignments; and (3) the expected final answer. During SFT, the model is trained to generate all three components within structured \texttt{<GRAPH>} and \texttt{<TOOL>} tags, enabling unambiguous parsing during evaluation.

\section{Dataset Statistics}
\label{app:dataset_statistics}

We provide comprehensive statistics for all evaluation benchmarks used in our experiments. TableBench and WikiTQ are single-table benchmarks, so their join depth is zero by construction. For TQA~\citep{qiu2024tqa}, statistics are computed from the processed splits used by our evaluation scripts. The TQA benchmark is organized into multiple scale configurations (8K, 16K, 32K, 64K, and 128K) that correspond to different context window budgets during inference; the underlying database schemas and question distributions remain consistent across scales.

\xhdr{TQA Benchmark Overview} The TQA benchmark comprises 770 question-answer pairs distributed across 77 unique relational databases. We follow a 90/10 train-validation split, yielding 693 training samples and 77 validation samples per scale. For scale-mixed training, we combine samples from multiple scales, resulting in 2,772 training examples and 308 validation examples. Each database contains between 2 and 6 tables (mean: 3.3 tables) with 10 to 41 columns per database (mean: 26.4 columns). The relational structure is characterized by foreign key constraints, with databases containing 0 to 5 foreign keys (mean: 2.5 foreign keys per database).

\xhdr{Question Type Distribution} The TQA training set exhibits a diverse distribution of question types designed to evaluate different reasoning capabilities. Count operations constitute the largest category (37.2\%), followed by value lookups (23.1\%), foreign key lookups requiring cross-table reasoning (11.8\%), and various aggregate operations including minimum (7.4\%), average (6.9\%), sum (6.8\%), and maximum (6.8\%). This distribution ensures balanced coverage of both single-table operations and multi-hop reasoning chains.

\xhdr{Structural Complexity} We categorize questions by their structural complexity based on the number of tables and reasoning hops required. Single-table queries (1T) account for approximately 88\% of samples, while two-table queries (2T) requiring foreign key traversal constitute the remaining 12\%. The maximum join depth observed is 2 tables, corresponding to 3-hop reasoning operations. Within the validation set, structural complexity is further stratified into categories including single-hop count, single-hop lookup, single-hop extreme aggregates (min/max), single-hop arithmetic aggregates (sum/avg), and two-table foreign key lookups.

\begin{table}[ht]
\centering
\caption{Benchmark statistics.}
\label{tab:dataset_stats}
\small
\resizebox{\textwidth}{!}{
\begin{tabular}{lcccccc}
\toprule
\textbf{Benchmark} & \textbf{\# Train} & \textbf{\# Val} & \textbf{Avg. tables/db} & \textbf{Avg. columns/db} & \textbf{Avg. FKs/db} & \textbf{Multi-table \%} \\
\midrule
TableBench & -- & 886 & 1.0 & 6.7 & 0.0 & 0.0\% \\
WikiTQ & 14,149 & 4,344 & 1.0 & N/A & 0.0 & 0.0\% \\
\midrule
TQA (per scale) & 693 & 77 & 3.3 & 26.4 & 2.5 & 11.8\% \\
TQA (scale-mix) & 2,772 & 308 & 3.3 & 26.4 & 2.5 & 11.8\% \\
\bottomrule
\end{tabular}}
\end{table}


Table~\ref{tab:dataset_stats} summarizes the key statistics across all benchmarks. For TQA, the average input length represents the tokenized Chain-of-Execution prompt length after schema-only serialization, which is substantially more compact than raw table serialization approaches. For external single-table benchmarks, column statistics are marked N/A where the benchmark release does not expose relational database metadata.

\section{Additional Experimental Results}\label{app:k_scale_type}
\xhdr{Effect of Schema-token Budget on Different Question Types}
\begin{figure}[ht]
    \centering
    \includegraphics[width=\linewidth]{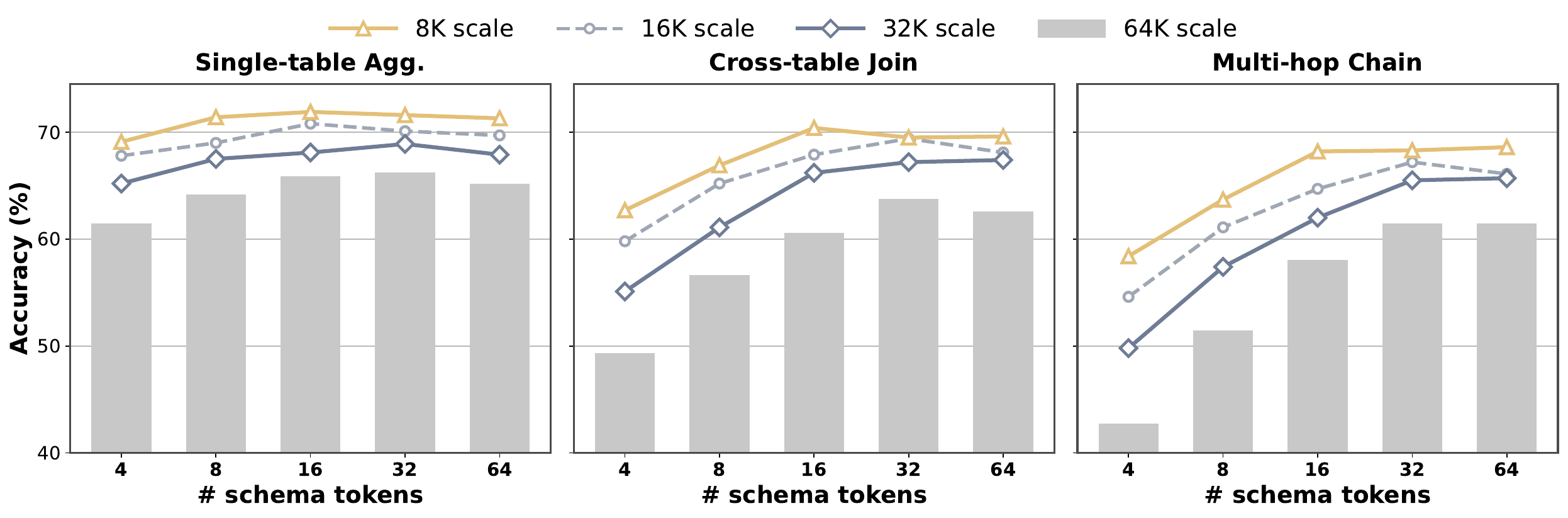}
    \caption{Effect of schema-token budget across question types and schema scales. Single-table aggregation is relatively insensitive to $K$, while cross-table join and multi-hop chain questions benefit more from moderate schema-token budgets, especially under larger schema scales. Average accuracy (\%) is reported.
}
    \label{fig:ablation_k_all_types}
\end{figure}
Figure~\ref{fig:ablation_k_all_types} extends the analysis of schema-token budget to different question types on different table scales (from 8K to 64K context). For single-table aggregation, performance is relatively stable across budgets, suggesting that these questions require limited schema information and are less sensitive to the number of schema tokens. In contrast, cross-table join and multi-hop questions benefit more clearly from increasing schema budgets, especially under larger schema scales, where few schema tokens may miss relevant relational paths. However, the gains saturate once it reaches a moderate range, suggesting that excessive schema capacity can
reintroduce irrelevant schema regions into the LLM context. This pattern indicates that schema tokens are most valuable for structurally demanding questions, but their effectiveness depends on balancing relational coverage with compactness.

\xhdr{End-to-End Inference Efficiency.}
To examine whether token reduction translates into practical computational savings, we measure end-to-end inference latency on TQA-Bench (16K) using the same Gemma3-12B backbone, decoding configuration, and a single A100 GPU with batch size 1. Table~\ref{tab:latency} reports the breakdown of schema processing or serialization, LLM prefill, and decoding with execution. StrucTab-R1 reduces total inference latency from 4.53s to 2.16s, achieving approximately a 2.1$\times$ speedup over raw-row direct prompting. The schema encoder introduces only a small overhead relative to the substantial LLM prefill cost avoided by eliminating raw-row serialization.

\begin{table}[htbp]
    \centering
    \caption{End-to-end inference latency on TQA-Bench (16K), measured with a Gemma3-12B backbone on a single A100 GPU (batch size 1).}
    \label{tab:latency}
    \small
    \resizebox{\linewidth}{!}{
    \begin{tabular}{lcccc}
        \toprule
        \textbf{Method} &
        \textbf{Schema / Serial. (ms)} &
        \textbf{Prefill (s)} &
        \textbf{Decode + Exec. (s)} &
        \textbf{Total (s)} \\
        \midrule
        Raw-row direct prompting
        & $55 \pm 20$ & $2.15 \pm 0.55$ & $2.32 \pm 0.14$ & $4.53 \pm 0.59$ \\
        CoE w/o schema encoder
        & $14 \pm 6$ & $0.24 \pm 0.07$ & $2.05 \pm 0.65$ & $2.30 \pm 0.66$ \\
        \textbf{StrucTab-R1}
        & $26 \pm 8$ & $0.25 \pm 0.07$ & $1.88 \pm 0.58$ & $\mathbf{2.16 \pm 0.59}$ \\
        \bottomrule
    \end{tabular}
    }
\end{table}

\xhdr{Comparison with Database-Interaction Baselines.}
To provide a more controlled comparison beyond raw-table prompting, we additionally evaluate zero-shot LLMs equipped with a database-interaction harness. Given the database schema, these models generate standard SQL/MongoDB queries and retrieve results through an external executor, without serializing full table contents into the LLM context. Unlike StrucTab-R1, these baselines do not use the CoE-specific tool library or structure-aware post-training. As shown in Table~\ref{tab:db_harness}, direct database access avoids the out-of-context failures of raw-row prompting, but the resulting accuracy remains consistently below StrucTab-R1-4B across all context scales. Together with the staged ablations in Figure~5, these results suggest that the gains arise not merely from avoiding raw-table serialization, but also from learning schema-grounded execution behavior. This comparison provides an additional DB-access control for open-source models rather than an exhaustive evaluation against optimized commercial-model agents.

\begin{table}[htbp]
    \centering
    \caption{Execution accuracy (\%) on TQA-Bench with zero-shot database-interaction baselines across different raw-table context scales.}
    \label{tab:db_harness}
    \small
    \setlength{\tabcolsep}{9pt}
    \begin{tabular}{lcccc}
        \toprule
        \textbf{Model} & \textbf{8K} & \textbf{16K} & \textbf{32K} & \textbf{64K} \\
        \midrule
        Qwen3-8B + DB harness
        & 57.3 & 55.8 & 52.6 & 52.9 \\
        Llama3-8B + DB harness
        & 52.4 & 52.6 & 51.3 & 51.1 \\
        Gemma3-4B + DB harness
        & 54.4 & 53.5 & 53.7 & 52.6 \\
        \midrule
        \textbf{StrucTab-R1-4B}
        & \textbf{70.6} & \textbf{68.9} & \textbf{69.4} & \textbf{64.7} \\
        \bottomrule
    \end{tabular}
\end{table}

\section{Discussion}\label{app:limitation}
\xhdr{LLM Usage} We used large language models as writing assistants to polish the manuscript, refine wording, improve clarity, and check grammar.

\xhdr{Limitation and Future Work} While \name improves token-efficient and schema-grounded multi-table reasoning, our current study focuses on benchmark databases with well-defined schemas and executable tool interfaces. Extending the framework to noisier real-world databases, evolving schemas, and richer tool libraries is an important direction for future work. In addition, our method relies on validated execution traces for supervision, and future work may explore more scalable trace generation and self-verification strategies.

\xhdr{Social Impact} From a broader perspective, \name aims to make structured-data reasoning more transparent by exposing selected schema regions and executable operations rather than producing opaque answers. As with other database-facing systems, deployment should ensure appropriate access control, privacy protection, and human oversight when operating on sensitive or high-stakes data.


\end{document}